\pdfoutput=1
\documentclass[letterpaper]{article}
\usepackage[preprint]{aaai2027}
\usepackage[hyphens]{url}
\usepackage{graphicx}
\usepackage{natbib}
\usepackage{caption}
\usepackage{amsmath}

\newtheorem{proposition}{Proposition}
\usepackage{booktabs}
\usepackage{amssymb}

\title{NLS: Native Local Search for Asymmetric Routing via Learned Guidance}
\author {
    Lejun Zhou\textsuperscript{\rm 1},
    Yi Ju\textsuperscript{\rm 1,2},
    Scott Moura\textsuperscript{\rm 1}
}
\affiliations {
    \textsuperscript{\rm 1}University of California, Berkeley\\
    \textsuperscript{\rm 2}Harvard University\\
    lejun@berkeley.edu, yi\_ju@seas.harvard.edu, smoura@berkeley.edu
}

\begin{document}

\maketitle

\begin{abstract}
Many real-world routing settings are inherently asymmetric because travel cost depends on direction. However, high-quality local search solvers, most notably the Lin--Kernighan--Helsgaun (LKH) family, typically handle asymmetry through the Jonker--Volgenant transformation, which expands an \(n\)-node asymmetric instance into a \(2n\)-node symmetric one. The absence of a native asymmetric search framework has consequently limited most learning-guided local search research to symmetric Euclidean routing problems. We close this gap on the solver side by developing a native local search for constrained asymmetric routing that operates directly on the original \(n\)-node directed representation. Beyond the solver itself, we introduce a learning framework tailored to the information consumed by local search. First, row--column cross-entropy trains the model to rank expert tour edges highly among incoming and outgoing candidates, aligning the learning objective with the decisions made during the search. Second, a constraint-informative supervision pretest supports training set filtering by identifying candidate training sets whose expert tours provide meaningful supervision for learning constraint-aware guidance. To our knowledge, our method is among the first to integrate learned incoming and outgoing edge rankings into native \(n\)-node local search for constrained asymmetric routing. Across synthetic benchmarks and real-world instances, our learning-guided local search achieves consistent improvements over LKH's \(\alpha\)-nearness candidate guidance on asymmetric routing problems.
\end{abstract}

\begin{links}
    \link{Code}{https://github.com/LejunZhou/NLS}
\end{links}

\section{Introduction}
Vehicle routing underpins logistics, distribution, and transportation systems, where even small improvements in route quality can translate into substantial operational savings~\cite{pop2024comprehensive,laporte1992traveling}. The routes used in practice must also respect capacity limits, customer time windows, and pickup--delivery precedence. Although symmetry is a useful approximation in many routing models, it fails on real road networks, where one-way streets, turn restrictions, road grade, and time-varying congestion make the cost from \(i\) to \(j\) differ from the cost from \(j\) to \(i\). This asymmetry appears directly in the realized travel times of the Amazon Last Mile Routing Research Challenge~\cite{merchan20222021}. We therefore focus on asymmetric routing problems in which asymmetric travel costs are intrinsic to the observed input rather than an artifact of the modeling formulation.

Classical work has approached routing through exact optimization and heuristic search. Exact formulations such as Miller--Tucker--Zemlin and Dantzig--Fulkerson--Johnson provide optimality guarantees but become difficult to solve at large scales~\cite{miller1960integer,dantzig1954solution}. Heuristic solvers trade such guarantees for scalability. Among them, the Lin--Kernighan--Helsgaun (LKH) solver achieves strong performance by combining deep \(k\)-opt search---removing \(k\) tour edges and reconnecting the segments more cheaply---with small candidate sets ranked by \(\alpha\)-nearness, allowing it to explore strong neighborhoods without enumerating all \(n^2\) edges~\cite{helsgaun2000effective,helsgaun2009general}. LKH-3 extends this search to capacity, time-window, and pickup--delivery constraints through a unified penalty mechanism~\cite{helsgaun2017extension}. For asymmetric costs, however, it still relies on the Jonker--Volgenant (JV) transformation~\cite{jonker1983transforming} rather than operating natively on directed edges. Native variable-depth search for asymmetric costs dates back to the Kanellakis--Papadimitriou (K\&P) heuristic~\cite{kanellakis1980local}, but that early method predates candidate guidance, constraint handling, and the rest of the modern LKH machinery.

In recent years, learning-based approaches initially focused on constructing tours directly. Pointer Networks and reinforcement-learning decoders generate a tour autoregressively~\cite{vinyals2015pointer,bello2016neural,kool2018attention}, whereas graph networks can predict a dense edge heatmap in a single forward pass~\cite{khalil2017learning,joshi2019efficient}. A complementary division of labor lets learning identify promising edges while a mature search procedure assembles the tour. NeuroLKH follows this strategy by replacing \(\alpha\)-nearness candidate scores with predictions from a sparse graph network while retaining LKH as the search engine~\cite{xin2021neurolkh}. VSR-LKH uses reinforcement learning to adapt candidate-edge selection during search~\cite{zheng2020combining}. Heatmap-guided Monte Carlo Tree Search (MCTS) methods similarly use learned edge scores as search priors~\cite{fu2021generalize,qiu2022dimes,min2023unsupervised,sun2023difusco}. These methods demonstrate the potential of learned guidance for Euclidean routing, but once search budgets are matched, it offers only limited gains over simple distance-based priors~\cite{xia2024position}. More importantly, the search underlying all of these methods continues to rely on symmetric travel costs: even heatmap-guided MCTS is essentially an LKH-class sequential \(k\)-opt search augmented with Upper Confidence Bound feedback. In constrained routing, \emph{Learning to Delegate} learns to select promising subproblems for reoptimization by a black-box solver~\cite{li2021delegate}. A smaller body of learning-based work directly addresses routing with asymmetric cost matrices. MatNet introduced matrix-encoded attention for the asymmetric traveling salesman problem (ATSP), while BQ-NCO, GOAL, and UniCO extended neural construction frameworks to settings that include asymmetric routing~\cite{kwon2021matrix,drakulic2023bq,drakulic2024goal,pan2025unico}. These approaches demonstrate that neural constructors can represent asymmetric costs and generate directed tours, but they do not establish the missing interface between directed predictions and mature local search. Consequently, two established lines remain disconnected: learning-based methods operate on the original asymmetric matrix, whereas mature LKH-based search still handles asymmetry through a doubled symmetric representation.

This disconnect exposes two coupled bottlenecks that limit effective learning-guided local search for asymmetric routing. The first is a solver--representation gap: LKH can incorporate learned directed scores only by transforming both the cost matrix and the guidance into a doubled symmetric representation, rather than consuming predictions on the original directed graph. The second is a supervision gap at both the objective and data levels. Existing heatmap objectives estimate edge-membership probabilities, whereas asymmetric local search consumes truncated, direction-specific rankings: outgoing candidates determine the available successors, while incoming candidates determine the available predecessors. Moreover, even a search-aligned objective cannot learn constraint-sensitive guidance if the expert tours are governed entirely by travel cost and contain little information about how the constraint shapes route structure. Expensive labeling and training can therefore be ineffective unless the candidate training set is first verified to contain a sufficiently strong constraint signal. We address these gaps with a native local search and a learning framework designed around the information that the search actually consumes. Our main contributions are:

\begin{itemize}
    \item \textbf{Native local search for constrained asymmetric routing.} We develop Native Local Search (NLS), a solver that searches directly on the original \(n\)-node directed representation, removing the JV transformation while retaining support for capacity, time-window, and pickup--delivery constraints. Under matched candidate sets, NLS delivers better solutions in less time than transformation-based LKH-3.

    \item \textbf{Search-aligned training loss and constraint supervision pretesting.} We use row--column cross-entropy to supervise successor and predecessor predictions for candidate selection, aligning the training objective with the decisions made during search. We further propose a low-cost constraint-informative supervision pretest that screens candidate training sets before large-scale labeling, admitting only those whose expert tours carry meaningful constraint signal.

    \item \textbf{Unified evaluation of asymmetric routing approaches.} We conduct a controlled comparison of exact, heuristic, and learning-based solvers spanning unconstrained and constrained asymmetric routing, on synthetic, real-world Amazon-derived, and public instances. Under matched search budgets, we jointly evaluate solution quality, constraint feasibility, and runtime, providing a reproducible reference for future research on asymmetric routing.
\end{itemize}

\section{Preliminary Analysis}
This section analyzes the two bottlenecks identified above. We first examine how LKH-class search behaves under asymmetry and show that the JV transformation doubles the problem representation without escaping the directed move restriction. We then show that existing training objectives supervise a different quantity than the one directed candidate selection consumes.

\subsection{LKH-Class Local Search under Asymmetry}

\paragraph{Sequential \(k\)-opt as the defining search mechanism.}
An LKH-class solver is distinguished not only by using \(k\)-opt moves, but by constructing them as variable-depth \emph{sequential exchanges}~\cite{lin1973effective,helsgaun2000effective}. Starting from a deleted tour edge, the search alternately adds a candidate edge and deletes the adjacent tour edge it exposes, keeping one pair of endpoints open. A change is accepted only when these endpoints close into a single improving tour; a complete depth-\(d\) close contains \(d\) removed and \(d\) added edges. Partial gains prune unpromising branches, and candidate lists, ranked by \(\alpha\)-nearness (the cost increase an edge forces on a minimum 1-tree), restrict the added edges at each step to a small set~\cite{helsgaun2000effective}.

\paragraph{How LKH-3 accommodates asymmetry.}
The sequential machinery of LKH-3 was designed for symmetric tours, where reversing a segment preserves internal edge costs, and its \(\alpha\)-nearness measure likewise relies on symmetry via an undirected minimum 1-tree. To accommodate asymmetry, LKH-3 applies the JV transformation, lifting an \(n\)-node asymmetric instance into an equivalent \(2n\)-node symmetric one (Appendix~D). Although exact, the JV transformation introduces \(n\) fixed pairing edges between arrival and departure vertices, imposing substantial overhead on both search and learned guidance. LKH-3 maintains tours and candidate sets over \(2n\) vertices despite only \(n\) routing decisions, while learned guidance must populate a \(2n\times 2n\) symmetric interface dominated by pairing and forbidden entries.

Because any valid transformed tour must retain all \(n\) pairing edges, reversing a segment induces forbidden arrival--arrival or departure--departure connections. Every feasible exchange in JV space is therefore strictly equivalent to an orientation-preserving reconnection of the original directed tour. LKH-AMZ explicitly recognizes that this restriction rules out 2-opt and employs sequential 3-opt and non-sequential 4-opt while retaining the JV transformation~\cite{cook2024constrained}. Thus, although the JV transformation (1983) followed Kanellakis and Papadimitriou's (K\&P, 1980) analysis of native directed search, lifting into a symmetric space does not circumvent the classical parity obstruction of orientation-preserving moves.

\begin{proposition}[Parity of sequential exchanges]
\label{prop:even-depth-sequential}
Let a directed Hamiltonian tour on \(n\) vertices be represented either natively or via the \(2n\)-vertex JV transformation. Consider any feasible sequential \(d\)-exchange that preserves the \(n\) fixed pairing edges (equivalently, keeps every directed segment in its forward orientation) and reconnects the \(d\) resulting segments in a single sequential chain. If \(d\) is even, no such reconnection forms a single valid Hamiltonian cycle.
\end{proposition}

The native orientation-preserving case recovers Theorem~2 of K\&P. Our proof and exact correspondence to feasible JV-space exchanges appear in Appendix~C. Consequently, LKH-3 pays the full \(2n\) representational and guidance cost of the JV transformation while gaining no even-depth sequential closures, leaving depths three and five as the shallowest usable moves.

\subsection{Why Existing Training Losses Are Misaligned with Directed Search}
Candidate-guided directed search consumes guidance in a specific form: for each node, a truncated ranking of outgoing candidates that determines its admissible successors, and a truncated ranking of incoming candidates that determines its admissible predecessors. Existing training objectives supervise neither ranking. The conventional heatmap objective treats tour edges as independent binary labels. Let \(\mathcal{A}=\{(i,j)\mid i\neq j\}\), \(Y\) be the adjacency matrix of a reference tour, and \(p_{ij}=\sigma(H_{ij})\). Weighted binary cross-entropy (WBCE) minimizes
\begin{equation}
\begin{aligned}
\mathcal{L}_{\mathrm{WBCE}}
=-\frac{1}{|\mathcal{A}|}
\sum_{(i,j)\in\mathcal{A}}
\Bigl[
& w_{+}Y_{ij}\log p_{ij} \\
&+w_{-}(1-Y_{ij})\log(1-p_{ij})
\Bigr].
\end{aligned}
\label{eq:weighted-bce}
\end{equation}
The class weights used by WBCE must be adapted to the directed label structure. A symmetric tour is commonly represented by labeling both orientations of each undirected edge, yielding \(2n\) positive entries, whereas a directed tour contains only \(n\). Directly reusing
the symmetric weights would therefore underweight positive directed edges. Removing this numerical confound by recomputing \(w_{+}\) and \(w_{-}\) from the directed labels makes WBCE a valid
classification baseline in the asymmetric setting, but it does not address its structural mismatch with candidate generation: WBCE still treats edges as independent binary decisions and penalizes every non-reference edge, including plausible alternatives and edges below the candidate cutoff whose calibrated probabilities are not consumed by the solver.

NeuroLKH connects learning more closely to candidate generation by using the predicted edge scores directly to construct LKH candidate sets~\cite{xin2021neurolkh}. Nevertheless, its edge objective remains an edge-wise BCE-type membership loss over a restricted support \(E^{*}\), containing the \(\gamma\) nearest outgoing edges of each node. This restriction is effective for symmetric Euclidean TSP, where geometric neighborhoods cover almost all optimal-tour edges, but it is unreliable for asymmetric constrained routing: capacity, time-window, and precedence constraints can make a distant directed edge essential. NeuroLKH additionally predicts a scalar node penalty \(\pi_i\), modifies symmetric costs as \(c_{ij}=s_{ij}+\pi_i+\pi_j\), and trains the penalties through degree violations in a minimum 1-tree. This loss relies on an undirected degree-two relaxation and does not represent the distinct incoming and outgoing roles or the feasibility constraints of asymmetric routing problems.

\section{Methodology}
\label{sec:methodology}
\begin{figure}[t]
    \centering
    \includegraphics[width=1\linewidth]{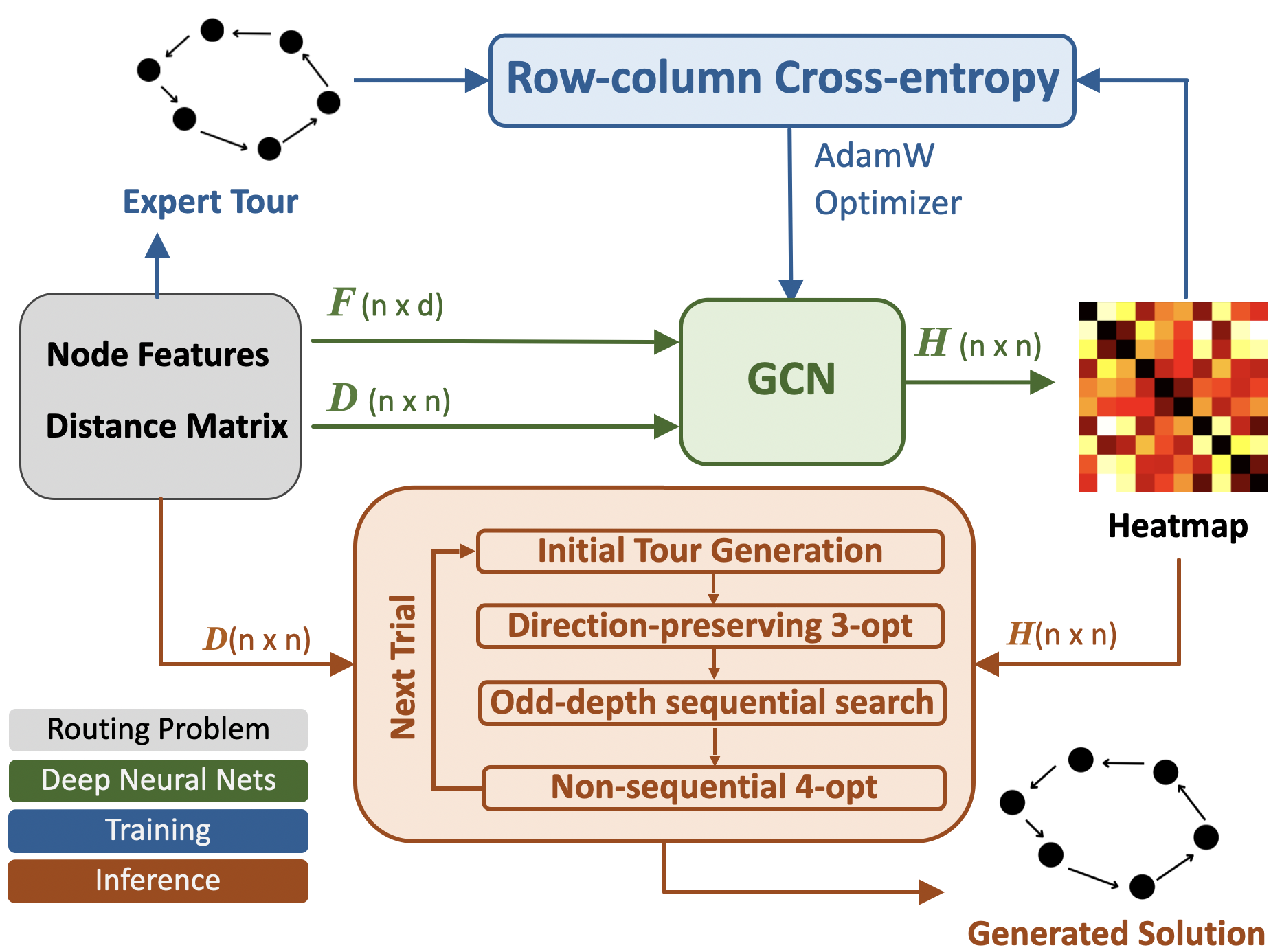}
    \caption{Model Training and Inference Pipeline}
    \label{fig:model_pipeline}
\end{figure}

Our method couples a native local search solver with a learning pipeline designed around the information that the solver consumes. An overview of the proposed model training and inference pipeline is illustrated in Figure~\ref{fig:model_pipeline}.

\paragraph{Routing problems.}
Let \(\mathcal R\) be a set of depot-to-depot routes that together visit each customer exactly once. All five problems minimize \(\sum_{r\in\mathcal R}\sum_{(i,j)\in r}c_{ij}\), where \(c_{ij}\) is the directed travel cost from \(i\) to \(j\). The asymmetric traveling salesman problem (ATSP) requires a single route. The asymmetric capacitated vehicle routing problem (ACVRP) allows at most \(m\) routes, each satisfying \(\sum_{i\in r}q_i\le Q\) for customer demands \(q_i\) and vehicle capacity \(Q\). Their time-window variants (ATSPTW and ACVRPTW, respectively) also require service at each customer \(i\) to begin within \([e_i,\ell_i]\) and each route to end by the depot deadline. The pickup-and-delivery traveling salesman problem (PDTSP) requires a single route with \(\pi(p)<\pi(d)\) for every pickup--delivery pair \((p,d)\), where \(\pi\) denotes visit order. Appendix~F gives detailed problem definitions and the corresponding constraint-violation penalties.

\subsection{Solver Side: Native Directed Local Search}
\label{sec:solver-side}
\paragraph{Directed candidate interface.}
Given directed edge scores \(H\in\mathbb{R}^{n\times n}\), the solver selects the top \(k\) off-diagonal entries of row \(i\) and column \(j\) to form the outgoing and incoming candidate sets \(\mathcal{C}^{+}_{k}(i)\) and \(\mathcal{C}^{-}_{k}(j)\), respectively. To construct the initial tour, it samples uniformly among admissible outgoing candidates at each step (Appendix~A).

\paragraph{Move evaluation and acceptance.}
A move \(M\) transforms tour \(T\) into \(T'\) by removing directed edges \(M^{-}\) and adding directed edges \(M^{+}\). Its cost gain is
\begin{equation}
G(M)=c(T)-c(T') =
\sum_{(i,j)\in M^{-}} c_{ij}
-
\sum_{(i,j)\in M^{+}} c_{ij}.
\label{eq:directed-gain}
\end{equation}
In the unconstrained setting, \(M\) is improving if \(G(M)>0\).

For constrained problems, let \(P_{\mathcal C}(T)\) measure the violation of tour \(T\). A move is improving if
\begin{equation}
P_{\mathcal C}(T') < P_{\mathcal C}(T),
\quad\text{or}\quad
P_{\mathcal C}(T') = P_{\mathcal C}(T)
\ \text{and}\
G(M)>0.
\end{equation}
Once a tour is feasible, the rule accepts only moves that preserve feasibility and strictly reduce travel cost.

\begin{figure}
    \centering
    \includegraphics[width=1\linewidth]{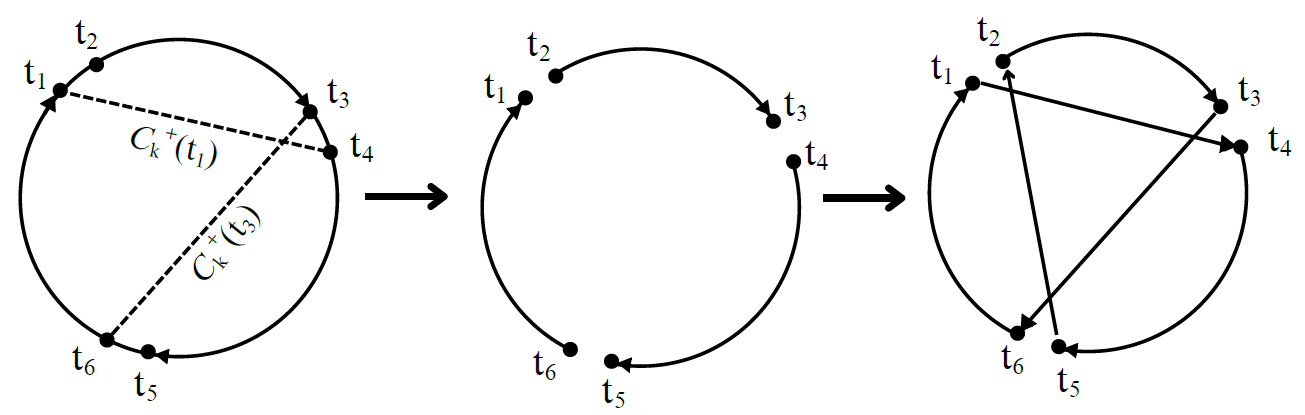}
    \caption{A Direction-Preserving 3-opt Move Example}
    \label{fig:3opt_example}
\end{figure}

\paragraph{Direction-preserving 3-opt.}
For each anchor edge \((t_1,t_2)\), with \(t_2=\operatorname{SUC}(t_1)\), we examine the unique 3-opt reconnection that preserves the orientation of all retained segments (Figure~\ref{fig:3opt_example}). Choosing \(t_4\in\mathcal{C}^{+}_{k}(t_1)\) and then \(t_6\in\mathcal{C}^{+}_{k}(t_3)\), where \(t_3=\operatorname{PRED}(t_4)\), inserts \((t_1,t_4)\) and \((t_3,t_6)\) in their scored directions. The predecessors of \(t_4\) and \(t_6\) determine the remaining cuts. Enumerating these choices costs \(O(k^2)\) per anchor.

\paragraph{Odd-depth sequential search.}
Starting from an anchor edge, we perform an LKH-style variable-depth search that alternates between inserting a candidate edge and removing the uniquely determined tour edge it exposes. We adopt this mechanism because variable-depth search is at the core of LKH's high performance and largely determines the final tour quality. Because the tour is directed, the partial sequence keeps two open endpoints with distinct roles: a head that lacks an incoming edge and a tail that lacks an outgoing edge. We extend the head using incoming candidates \(\mathcal{C}^{-}_{k}\) and the tail using outgoing candidates \(\mathcal{C}^{+}_{k}\). As in the 3-opt move, each extension selects a candidate edge scored in its true direction, while the removed edges and the final closing edge are uniquely determined.

At eligible depths, the solver tests whether the open sequence can be closed into a single improving tour. As established in Proposition~\ref{prop:even-depth-sequential}, a direction-preserving sequential exchange cannot form a single Hamiltonian cycle at even depths. We therefore evaluate only depth-three and depth-five closures, while handling even-order improvements through the non-sequential 4-opt procedure described below. The search is repeated over the active anchor edges until the current descent is exhausted.

\begin{figure}
    \centering
    \includegraphics[width=1\linewidth]{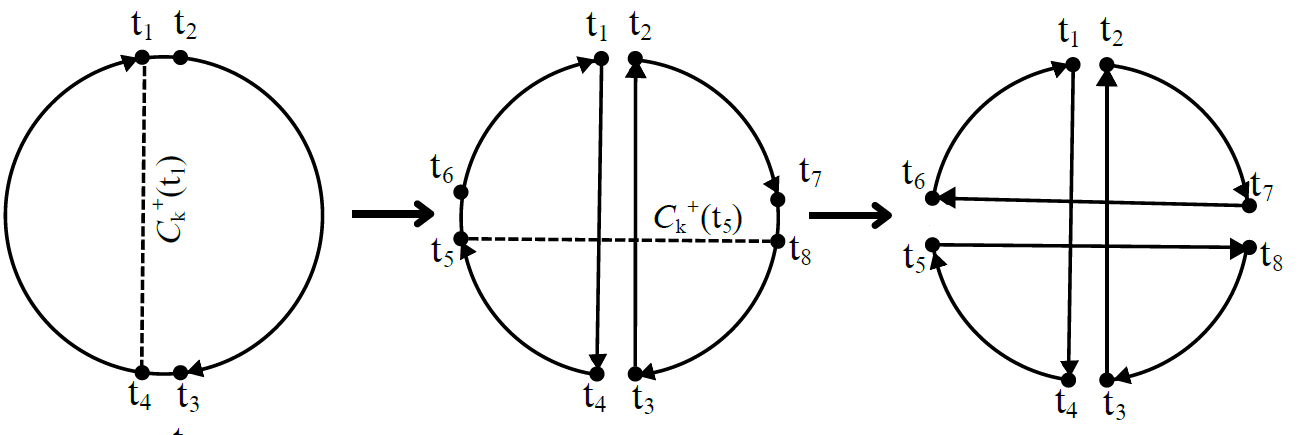}
    \caption{A Non-sequential 4-opt Move Example}
    \label{fig:4opt_example}
\end{figure}

\paragraph{Non-sequential 4-opt search.}
After the sequential search, we invoke a non-sequential 4-opt procedure that realizes the even-order improvements beyond the reach of the odd-depth sequential search. From each anchor edge \((t_1,t_2)\), we select \(t_4\in\mathcal{C}^{+}_{k}(t_1)\) and set \(t_3=\operatorname{PRED}(t_4)\). Replacing \((t_1,t_2)\) and \((t_3,t_4)\) with \((t_1,t_4)\) and \((t_3,t_2)\) splits the tour into two directed cycles. The two cycles are then merged by removing one tour edge from each and inserting two cross-cycle edges, whose selection again branches on the outgoing candidate sets. This reconnection preserves the forward orientation of all retained segments and restores a single directed tour. With each cycle scan restricted to \(b\) cut positions, the patch search costs only \(O(bk)\) per split (Figure~\ref{fig:4opt_example}).

Together, these components define a single trial of our local search. The search then repeats from a perturbed tour until the prescribed maximum number of trials is reached. Appendix~A details the complete trial-level search procedure and the full construction of each move.

\subsection{Learning Side: Search-Aligned Guidance and Training-Set Pretesting}
\label{sec:learning-side}
Our neural model represents asymmetric routing instances using entries of the distance matrix as initial edge features and constraint-related attributes as node features. For unconstrained ATSP, which has no node-level constraint attributes, we use only randomly initialized node features. These representations are processed by a residual gated GCN~\cite{joshi2019efficient} to produce the directed score matrix \(H\in\mathbb{R}^{n\times n}\) consumed by the solver's candidate interface. The complete network architecture and implementation details are provided in Appendix~B.

\paragraph{Row--column cross-entropy.}
We train the guidance model in a supervised manner. For each training instance, a fixed expert solver first generates a high-quality feasible tour \(T^{*}\), which serves as the supervision label. Let \(\sigma(i)\) denote the successor of node \(i\) in \(T^{*}\), and let \(\sigma^{-1}(j)\) denote the predecessor of node \(j\). After masking self-loops, we normalize the edge logits \(H\) along both axes:
\begin{equation}
p^{+}_{ij}
=
\frac{\exp H_{ij}}{\sum_{m\neq i}\exp H_{im}},
\qquad
p^{-}_{ij}
=
\frac{\exp H_{ij}}{\sum_{m\neq j}\exp H_{mj}}.
\label{eq:row-column-probabilities}
\end{equation}
We average the row and column cross-entropies to obtain
\begin{equation}
\mathcal{L}_{\mathrm{rank}}
=
\frac{1}{2}
\left(
-\frac{1}{n}\sum_{i=1}^{n}\log p^{+}_{i\,\sigma(i)}
-\frac{1}{n}\sum_{j=1}^{n}\log p^{-}_{\sigma^{-1}(j)\,j}
\right).
\label{eq:ranking-loss}
\end{equation}
The row term promotes the reference successor against the edges competing for membership in \(\mathcal{C}^{+}_{k}(i)\), and the column term does the same for the reference predecessor in \(\mathcal{C}^{-}_{k}(j)\). Each row and column contributes one categorical target, so no class reweighting is required, and log-softmax preserves gradients even for confidently misranked edges.

\paragraph{Constraint-informative supervision pretest.} Before committing to large-scale labeling, we draw a small pilot subset \(\mathcal{S}\) from the candidate training set and pretest this subset for \emph{constraint bindingness}. Let \(q\) denote a constraint channel, such as demands, time windows, or pickup--delivery pairings, and let \(a_q\) denote its original assignment to customer nodes. For each original instance \(I_o\in\mathcal{S}\), we construct two matched variants while keeping the travel costs and all other attributes fixed: a relaxed instance \(I_r\), in which \(q\) is disabled, and a placement-permuted instance \(I_p\), in which \(a_q\) is reassigned across customers. A fixed expert solver \(E\) then produces \(T_x=E(I_x)\) for \(x\in\{o,r,p\}\).

A candidate training set is first required to be \emph{labelable}, meaning that \(E\) consistently returns feasible tours for its original instances. We then measure bindingness using two statistics:
\begin{equation}
\begin{aligned}
\mathrm{cost}_{r}^{(q)}
&=
\mathbb{E}_{I\sim\mathcal{S}}
\left[
\frac{c(T_r)-c(T_o)}{c(T_o)}
\right]
< -5\%,\\
\mathrm{excl}_{p}^{(q)}
&=
\Pr_{I\sim\mathcal{S}}
\left[
P_q(T_p;a_q)>0
\right]
> 95\%.
\end{aligned}
\label{eq:bindingness-statistics}
\end{equation}
Here, \(c(T)\) is the travel cost of tour \(T\); \(\mathbb{E}_{I\sim\mathcal{S}}\) and \(\Pr_{I\sim\mathcal{S}}\) are the empirical mean and fraction over the pilot subset; and \(P_q(T;a_q)\) is the violation penalty obtained by evaluating \(T\) under the original assignment \(a_q\), with \(P_q=0\) if and only if \(T\) satisfies \(q\). Thus, \(\mathrm{cost}_{r}^{(q)}\) measures the cost reduction enabled by removing \(q\), whereas \(\mathrm{excl}_{p}^{(q)}\) measures how often a tour optimized after permuting the constraint attributes becomes infeasible under their original placement. Only labelable training sets satisfying both criteria on this pilot subset proceed to full-scale expert labeling and model training. This low-cost pretest therefore identifies candidate training sets whose expert tours carry usable supervision about how the constraint shapes route structure. Further construction and evaluation details are provided in Appendix~G.

\section{Experiments}
\subsection{Experimental Setup}
\label{subsec:experimental-setup}
\begin{table*}[t]
\centering
\small
\setlength{\tabcolsep}{1pt}
\begin{tabular}{@{}lrrrrrrrrrrrrrrr@{}}
\toprule
Methods &
\multicolumn{3}{c}{ATSP} & \multicolumn{3}{c}{ACVRP} &
\multicolumn{3}{c}{ATSPTW} & \multicolumn{3}{c}{ACVRPTW} &
\multicolumn{3}{c}{PDTSP} \\
\cmidrule(lr){2-4}\cmidrule(lr){5-7}\cmidrule(lr){8-10}\cmidrule(lr){11-13}\cmidrule(lr){14-16}
& Gap \(\downarrow\) & Feas. \(\uparrow\) & Time \(\downarrow\) &
Gap \(\downarrow\) & Feas. \(\uparrow\) & Time \(\downarrow\) &
Gap \(\downarrow\) & Feas. \(\uparrow\) & Time \(\downarrow\) &
Gap \(\downarrow\) & Feas. \(\uparrow\) & Time \(\downarrow\) &
Gap \(\downarrow\) & Feas. \(\uparrow\) & Time \(\downarrow\) \\
\midrule
Concorde & 0.000* & 128/128 & 31.783 & - & - & - & - & - & - & - & - & - & - & - & -  \\
LKH-3 (\(\times\)1) & 1.998 & 128/128 & 0.149 & 9.082 & 128/128 & 0.056 & 8.803 & 94/128 & 0.104 & 12.300 & 107/128 & 0.089 & 9.406 & 119/128 & 0.057  \\
LKH-3 (\(\times\)10) & 0.418 & 128/128 & 0.217 & 4.452 & 128/128 & 0.092 & 4.635 & 123/128 & 0.288 & 6.901 & 126/128 & 0.153 & 5.483 & 128/128 & 0.076  \\
LKH-3 (\(\times\)100) & 0.076 & 128/128 & 0.383 & 1.025 & 128/128 & 0.383 & 1.228 & 128/128 & 1.349 & 2.039 & 128/128 & 0.546 & 1.463 & 128/128 & 0.208  \\
LKH-3 (\(\times\)1000) & 0.016 & 128/128 & 0.723 & 0.000* & 128/128 & 3.149 & 0.000* & 128/128 & 10.771 & 0.000* & 128/128 & 4.107 & 0.000* & 128/128 & 1.475  \\
LKH-L (\(\times\)100) & 0.094 & 128/128 & 0.394 & 0.846 & 128/128 & 0.441 & 1.096 & 128/128 & 1.371 & 1.558 & 128/128 & 0.583 & 2.018 & 128/128 & 0.201  \\
MatNet & 55.492 & 128/128 & 1.441 & - & - & - & - & - & - & - & - & - & - & - & -   \\
UniCO & 9.076 & 128/128 & 0.685 & - & - & - & - & - & - & - & - & - & - & - & -  \\
GOAL & 7.591 & 128/128 & 0.870 & 4.399 & 128/128 & 0.861 & - & - & - & 33.950 & 128/128 & 0.970 & - & - & -  \\
NLS-N (\(\times\)100) & 0.067 & 128/128 & 0.112 & 1.154 & 128/128 & 0.458 & 3.888 & 127/128 & 0.522 & 1.947 & 128/128 & 0.397 & 0.852 & 128/128 & 0.128 \\
\textbf{NLS-L (\(\times\)1)} & \textbf{1.275} & \textbf{128/128} & \textbf{0.029} & \textbf{7.300} & \textbf{128/128} & \textbf{0.016} & \textbf{9.756} & \textbf{114/128} & \textbf{0.017} & \textbf{9.629} & \textbf{113/128} & \textbf{0.016} & \textbf{7.880} & \textbf{126/128} & \textbf{0.032} \\
\textbf{NLS-L (\(\times\)10)} & \textbf{0.305} & \textbf{128/128} & \textbf{0.050} & \textbf{2.861} & \textbf{128/128} & \textbf{0.062} & \textbf{4.488} & \textbf{127/128} & \textbf{0.058} & \textbf{4.244} & \textbf{128/128} & \textbf{0.090} & \textbf{3.790} & \textbf{128/128} & \textbf{0.048}  \\
\textbf{NLS-L (\(\times\)100)} & \textbf{0.045} & \textbf{128/128} & \textbf{0.167} & \textbf{0.594} & \textbf{128/128} & \textbf{0.301} & \textbf{0.686} & \textbf{128/128} & \textbf{0.429} & \textbf{1.022} & \textbf{128/128} & \textbf{0.369} & \textbf{0.547} & \textbf{128/128} & \textbf{0.096} \\
\textbf{NLS-L (\(\times\)1000)} & \textbf{0.009} & \textbf{128/128} & \textbf{0.748} & \(\boldsymbol{-}\)\textbf{0.178} & \textbf{128/128} & \textbf{3.118} & \(\boldsymbol{-}\)\textbf{0.327} & \textbf{128/128} & \textbf{4.703} & \(\boldsymbol{-}\)\textbf{0.559} & \textbf{128/128} & \textbf{3.484} & \(\boldsymbol{-}\)\textbf{0.396} & \textbf{128/128} & \textbf{0.494} \\
\midrule
 &
\multicolumn{3}{c}{Amazon ATSP} & \multicolumn{3}{c}{Amazon ACVRP} &
\multicolumn{3}{c}{Amazon ACVRPTW} & \multicolumn{3}{c}{AFG ATSPTW} &
\multicolumn{3}{c}{ATSP1000} \\
\cmidrule(lr){2-4}\cmidrule(lr){5-7}\cmidrule(lr){8-10}\cmidrule(lr){11-13}\cmidrule(lr){14-16}
& Gap \(\downarrow\) & Feas. \(\uparrow\) & Time \(\downarrow\) &
Gap \(\downarrow\) & Feas. \(\uparrow\) & Time \(\downarrow\) &
Gap \(\downarrow\) & Feas. \(\uparrow\) & Time \(\downarrow\) &
Gap \(\downarrow\) & Feas. \(\uparrow\) & Time \(\downarrow\) &
Gap \(\downarrow\) & Feas. \(\uparrow\) & Time \(\downarrow\) \\
\midrule
Concorde & 0.000* & 128/128 & 52.223 & - & - & - & - & - & - & - & - & - & - & - & -  \\
LKH-3 (\(\times\)1) & 1.707 & 128/128 & 0.179 & 4.374 & 128/128 & 0.087 & 4.472 & 46/128 & 0.243 & 0.305 & 46/49 & 0.054 & 2.745 & 100/100 & 3.818  \\
LKH-3 (\(\times\)10) & 0.338 & 128/128 & 0.274 & 2.850 & 128/128 & 0.107 & 2.925 & 92/128 & 0.427 & 0.132 & 48/49 & 0.109 & 1.084 & 100/100 & 3.934  \\
LKH-3 (\(\times\)100) & 0.059 & 128/128 & 0.436 & 0.802 & 128/128 & 0.279 & 0.816 & 126/128 & 1.566 & 0.039 & 49/49 & 0.494 & 0.365 & 100/100 & 4.724  \\
LKH-3 (\(\times\)1000) & 0.012 & 128/128 & 1.848 & 0.000* & 128/128 & 2.065 & 0.000* & 128/128 & 11.768 & 0.000* & 49/49 & 3.902 & 0.000* & 100/100 & 12.261  \\
LKH-L (\(\times\)100) & 0.031 & 128/128 & 0.362 & 2.168 & 128/128 & 0.335 & -1.425 & 128/128 & 1.726 & 0.036 & 49/49 & 0.445 & 0.739 & 100/100 & 13.688  \\
MatNet & 89.452 & 128/128 & 4.533  & - & - & - & - & - & - & - & - & - & - & - & -   \\
UniCO & 27.511 & 128/128 & 1.202 & - & - & - & - & - & - & - & - & - & - & - & -  \\
GOAL & 10.472 & 128/128 & 1.311 & 9.212 & 128/128 & 1.955 & 47.320 & 128/128 & 2.490 & - & - & - & 22.792 & 100/100 & 40.252  \\
NLS-N (\(\times\)100) & 0.025 & 128/128 & 0.231 & 0.260 & 128/128 & 0.376 & 1.350 & 126/128 & 1.078 & 0.132 & 49/49 & 0.460 & 0.728 & 100/100 & 3.335 \\
\textbf{NLS-L (\(\times\)1)} & \textbf{1.207} & \textbf{128/128} & \textbf{0.043} & \textbf{3.227} & \textbf{128/128} & \textbf{0.029} & \textbf{6.419} & \textbf{59/128} & \textbf{0.066} & \textbf{0.611} & \textbf{49/49} & \textbf{0.012} & \textbf{2.304} & \textbf{100/100} & \textbf{2.885} \\
\textbf{NLS-L (\(\times\)10)} & \textbf{0.276} & \textbf{128/128} & \textbf{0.075} & \textbf{1.650} & \textbf{128/128} & \textbf{0.041} & \textbf{2.179} & \textbf{107/128} & \textbf{0.197} & \textbf{0.201} & \textbf{49/49} & \textbf{0.056} & \textbf{0.632} & \textbf{100/100} & \textbf{3.447}  \\
\textbf{NLS-L (\(\times\)100)} & \textbf{0.011} & \textbf{128/128} & \textbf{0.374} & \textbf{0.245} & \textbf{128/128} & \textbf{0.186} & \(\boldsymbol{-}\)\textbf{2.982} & \textbf{128/128} & \textbf{0.799} & \textbf{0.030} & \textbf{49/49} & \textbf{0.357} & \textbf{0.197} & \textbf{100/100} & \textbf{4.286} \\
\textbf{NLS-L (\(\times\)1000)} & \textbf{0.001} & \textbf{128/128} & \textbf{1.655} & \(\boldsymbol{-}\)\textbf{0.160} & \textbf{128/128} & \textbf{1.886} & \(\boldsymbol{-}\)\textbf{4.446} & \textbf{128/128} & \textbf{7.036} & \textbf{0.000} & \textbf{49/49} & \textbf{2.973} & \(\boldsymbol{-}\)\textbf{0.017} & \textbf{100/100} & \textbf{11.517} \\
\bottomrule
\end{tabular}
\caption{Overall results across problem families. The upper panel reports training-scale evaluations (128 synthetic 100-node instances per family); the lower panel reports transfer evaluations without retraining: Amazon benchmarks derived from real last-mile data (128 instances each), the public AFG benchmark (49 instances, \(11 \le n \le 232\)), and ATSP1000 (100 synthetic 1000-node instances). Values marked with * serve as the reference of the relative optimality gap for each family (verified ATSP optima or the LKH-3 solution with 1{,}000 trials otherwise); negative gaps improve on the reference. `-' denotes a family the method does not support. NLS-N and NLS-L denote NLS with cost-nearest and learned candidates, respectively; LKH-L denotes the LKH local search run with our learned candidates after JV transformation; UniCO abbreviates UniCO-MatPOENet, and \((\times\)trials\()\) is the number of search trials. Our NLS with learned guidance is shown in bold.}
\label{tab:Overall Results}
\end{table*}
\paragraph{Training setting and data generation.}
For each problem class, we train a 10-layer residual gated GCN with 719{,}745 trainable parameters on 50{,}000 labeled instances produced by family-specific generators. Expert tours are produced by Concorde~\cite{applegate2006concorde} on JV-transformed ATSP instances and by LKH-3~\cite{helsgaun2017extension} for the constrained routing families. Appendices~E and~G provide the hardware, training settings, training curves, instance generation, and labeling details.

\paragraph{Test data.}
Held-out synthetic test sets are generated with disjoint random seeds. Real-world benchmarks are derived from the travel-time data of the 2021 Amazon Last Mile Routing Research Challenge~\cite{merchan20222021} (Appendix~H), and we additionally evaluate on the public AFG/RBG stacker-crane ATSPTW benchmark~\cite{ascheuer2001solving}. Test-set sizes and instance scales are given in the caption of Table~\ref{tab:Overall Results}.

\paragraph{Evaluation metrics.}
For each returned tour we report the relative optimality gap to a fixed per-family reference, marked by * in Table~\ref{tab:Overall Results}. Mean gaps are calculated over feasible runs only. We also report the number of feasible solutions (\emph{Feas.}) and the mean end-to-end wall-clock time per instance, including both candidate generation and local search.

\paragraph{Compared methods.}
We compare against Concorde applied to JV-transformed ATSP instances (exact), LKH-3 with its \(\alpha\)-nearness candidates (classical heuristic) or our learned guidance after transformation, and the autoregressive neural constructors MatNet~\cite{kwon2021matrix}, UniCO~\cite{pan2025unico}, and GOAL~\cite{drakulic2024goal}, each evaluated with its best released checkpoint on the families its implementation supports. Our NLS solver runs under the same trial budgets using either cost-nearest candidates or learned guidance.

\subsection{Results and Discussions}

\begin{table*}[!t]
  \centering
  \small
  \setlength{\tabcolsep}{5pt}
  \renewcommand{\arraystretch}{1.12}
  \begin{tabular}{@{}llccccccc@{}}
    \toprule
    Loss & Problem
      & S@2 $\uparrow$
      & P@2 $\uparrow$
      & S@5 $\uparrow$
      & P@5 $\uparrow$
      & \(\times\)1 $\downarrow$
      & \(\times\)10 $\downarrow$
      & \(\times\)100 $\downarrow$ \\
    \midrule
    Weighted BCE
      & ATSP
      & 76.53 & 77.73
      & 97.08 & 97.12
      & 1.752 & 1.004 & 0.341 \\
    \textbf{Row+Column CE}
      & ATSP
      & \textbf{77.69} & \textbf{79.01}
      & \textbf{97.68} & \textbf{97.97}
      & \textbf{1.275} & \textbf{0.305} & \textbf{0.045} \\
    \midrule
    Weighted BCE
      & ACVRP
      & 61.72 & 62.43
      & 87.79 & 88.53
      & 9.130 & 3.882 & 1.258 \\
    \textbf{Row+Column CE}
      & ACVRP
      & \textbf{62.63} & \textbf{64.05}
      & \textbf{88.74} & \textbf{89.13}
      & \textbf{7.300} & \textbf{2.861} & \textbf{0.594} \\
    \bottomrule
  \end{tabular}
  \caption{Comparison of weighted BCE and row--column cross-entropy (Row+Column CE). S@$k$ and P@$k$ measure successor and predecessor recall
  within the top-$k$ outgoing and incoming candidate lists, respectively.
  The \(\times\)trials columns report mean gap (\%) to the fixed reference.}
  \label{tab:loss-comparison}
\end{table*}

\begin{table*}[!t]
  \centering
  \small
  \setlength{\tabcolsep}{6pt}
  \renewcommand{\arraystretch}{1.12}
  \begin{tabular}{@{}llcccccc@{}}
    \toprule
    & & \multicolumn{2}{c}{\(\times\)1}
      & \multicolumn{2}{c}{\(\times\)10}
      & \multicolumn{2}{c}{\(\times\)100} \\
    \cmidrule(lr){3-4}
    \cmidrule(lr){5-6}
    \cmidrule(l){7-8}
    CI Test & Problem
      & Gap (\%) $\downarrow$ & Feas. $\uparrow$
      & Gap (\%) $\downarrow$ & Feas. $\uparrow$
      & Gap (\%) $\downarrow$ & Feas. $\uparrow$ \\
    \midrule
    Accept & ACVRP
      & 3.227 & 128/128
      & 1.650 & 128/128
      & 0.245 & 128/128 \\
    Reject & ACVRP
      & 10.363 & 128/128
      & 3.528 & 128/128
      & 1.082 & 128/128 \\
    \midrule
    Accept & ATSPTW
      & 0.611 & 49/49
      & 0.201 & 49/49
      & 0.030 & 49/49 \\
    Reject & ATSPTW
      & 1.853 & 48/49
      & 0.365 & 49/49
      & 0.130 & 49/49 \\
    \midrule
    Accept & ACVRPTW
      & 6.419 & 59/128
      & 2.179 & 107/128
      & -2.982 & 128/128 \\
    Reject & ACVRPTW
      & 11.985 & 45/128
      & 6.954 & 100/128
      & 2.162 & 128/128 \\
    \bottomrule
  \end{tabular}
  \caption{Cross-cell evaluation of the constraint-informative supervision pretest (CI
  test). Accept and Reject denote the training-set condition, while
  Problem specifies the held-out evaluation set consisting of
  real-world instances. Gap is the mean
  relative gap (\%) to the corresponding fixed reference from LKH-3 (1000 Trials), and Feas.
  reports the number of feasible solutions out of the instances in each evaluation set.}
  \label{tab:ci-test}
\end{table*}

Main results are shown in Table~\ref{tab:Overall Results}. In the following, RQ1 isolates the solver-side contribution of the native search with learning removed; RQ2--RQ4 discuss performance, efficiency, and generalization; RQ5--RQ6 analyze the ablations on the training loss and the supervision pretest.

\begin{figure}[tb]
    \centering
    \includegraphics[width=\columnwidth]{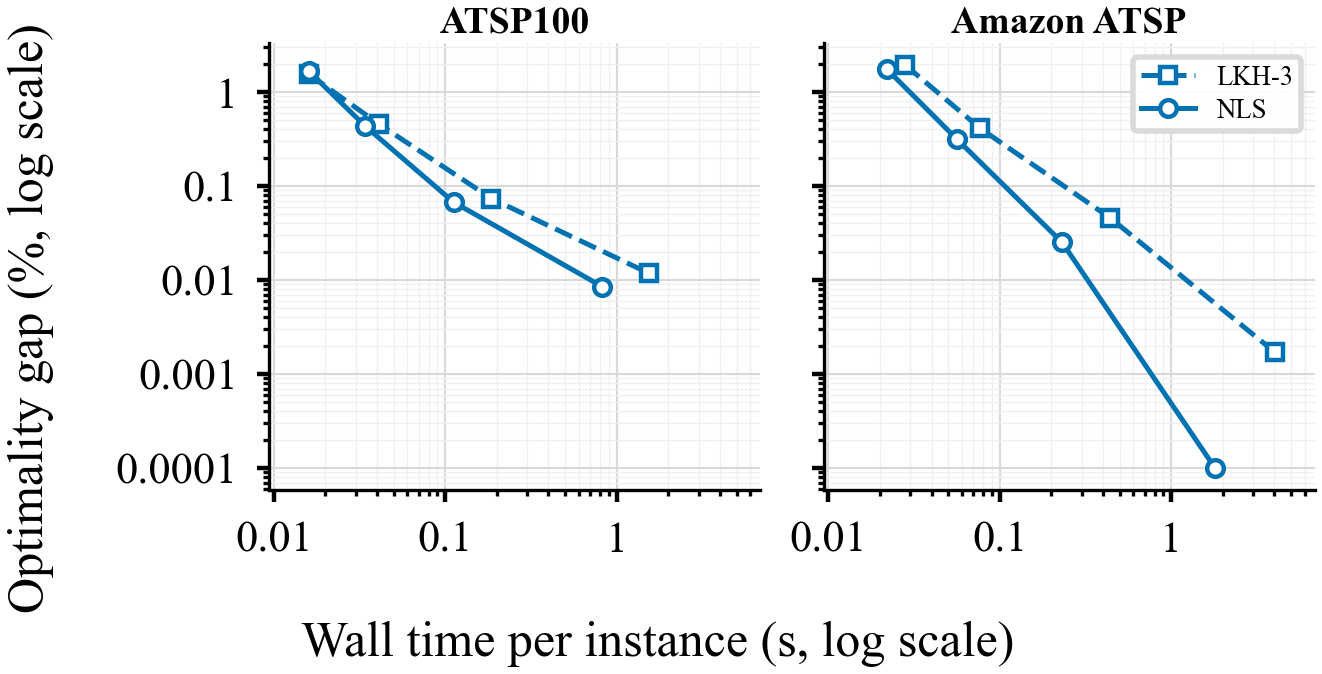}
    \caption{Quality–time trade-offs under matched cost-nearest candidates on ATSP100 (left) and Amazon ATSP (right). Both solvers use the same candidate-list size without neural guidance. Each trajectory's four markers follow \(\mathrm{MAX\_TRIALS}=1,10,100,1000\) from left to right.}
    \label{fig:solver-tradeoff}
\end{figure}

\paragraph{RQ1: Solver-side comparison.}
To isolate the contribution of the search algorithm, we disable neural guidance and equip both LKH-3 and NLS with identical cost-nearest candidate sets constructed from the original asymmetric cost matrix. LKH-3 operates on the JV-transformed representation, whereas NLS searches directly on the original directed graph. On ATSP100 and Amazon ATSP (Figure~\ref{fig:solver-tradeoff}), the NLS trajectory lies consistently to the lower left of LKH-3’s, demonstrating a Pareto improvement in solution quality and wall-clock time across matched trial budgets.

\paragraph{RQ2: Performance.}
Across the training-scale families, the learned-guided native search matches or improves on LKH-3 at almost every matched trial budget, and the advantage widens as constraints are added: at the full budget, NLS achieves negative gaps on all four constrained families, improving on the very solver that defines the reference. NLS also reaches feasibility earlier on the time-window families, which we attribute to the penalty-first acceptance rule. The neural constructors are not competitive on any family they support: NLS surpasses them within at most ten trials. Comparing the nearest and learned rows at the same budget confirms that the learned guidance itself drives these gains, and the margin is largest on the time-window families, whose constraints are invisible to distance-only rankings. NLS-L also beats LKH-L on every family, showing that our native search makes better use of the learned guidance.

\paragraph{RQ3: Efficiency.}
Every performance claim above holds at equal or lower wall-clock cost: on ATSP, a single NLS trial reaches 1.275\% in 0.029\,s, below LKH-3's 1.998\% at about a fifth of the runtime, extending the solver-side Pareto advantage of Figure~\ref{fig:solver-tradeoff} to learned guidance. Neural constructors also offer no runtime advantage, as ten NLS trials take only a fraction of the time required for a single GOAL forward pass. The few cells in which LKH-3 retains a nominally lower mean gap rest on either a smaller feasible subset or several times the runtime. These exceptions therefore do not change the quality--time ordering.

\paragraph{RQ4: Generalization.}
Each transfer benchmark uses the model trained on synthetic 100-node instances of the corresponding problem family without retraining. NLS keeps its advantage over LKH-3 at every budget on Amazon ATSP and ACVRP, restores full feasibility on Amazon ACVRPTW far earlier and overtakes LKH-3's full-budget reference with an order of magnitude fewer trials, recovers all published AFG optima faster than LKH-3 with full feasibility from the first trial, and leads at every budget on ATSP1000, ten times the training size. The neural constructors instead degrade sharply off-distribution, most severely on larger instances and jointly constrained real-world data, exactly where transfer is hardest. The contrast is structural: local search evaluates the true costs of the instance at hand and uses learning only to reorder candidates, so NLS degrades gracefully under distribution shift, whereas the constructors must decode tours from a policy fit to the training distribution.

\paragraph{RQ5: Effect of the training loss.}
Table~\ref{tab:loss-comparison} compares row--column cross-entropy against weighted BCE under identical networks, data, and training budgets. Row+Column CE improves every candidate-recall statistic and every downstream gap on both families, and small recall gains are amplified downstream: on ATSP100, raising S@5 by only $0.60$ percentage points (from $97.08\%$ to $97.68\%$) reduces the 10-trial optimality gap from $1.004\%$ to $0.305\%$, a $69.6\%$ relative reduction, while on ACVRP the 100-trial gap decreases from $1.258\%$ to $0.594\%$. This amplification is consistent with the discrete nature of candidate selection: recovering even a few reference edges near the top-$k$ boundary can make critical reconnections available to the search.

\paragraph{RQ6: Constraint-informative supervision.}
Table~\ref{tab:ci-test} isolates the value of the pretest by holding the model and training setting fixed while varying whether the training set passes the test. Models trained on accepted sets consistently outperform those trained on rejected ones; larger search budgets narrow the gap but do not close it. The pretest thus provides an ex ante indicator of whether expert tours from a candidate training set contain constraint-relevant structure that transfers to learned guidance.

\section{Conclusion and Future Work}
NLS searches the original $n$-node directed representation using learned candidate rankings. Row--column cross-entropy trains the guidance, and a pretest screens for constraint-informative supervision before large-scale labeling. Across five problem families, NLS improves the quality--time trade-off over LKH-3, beats its full-budget references on all constrained families, and outperforms neural constructors. Ablations show gains from both learning components. Without retraining, the learned guidance transfers to real-world routing benchmarks and larger-scale instances. Future work will tackle more complex multi-vehicle routing and use the pretest to guide training data generation.

\FloatBarrier

\appendix
\setcounter{secnumdepth}{2}
\onecolumn
\section{Native Search Workflow}
\label{appendix:Local seach}

\subsection{Trial-Level Search Workflow}

\paragraph{Initial tour construction.}
The initial tour is constructed directly in the original directed graph. Starting from the first node, the procedure repeatedly chooses an unvisited successor of the current node, giving priority to admissible candidate edges. When several such edges are available, one is sampled uniformly to preserve restart diversity. If the candidate set contains no admissible successor, the procedure falls back to the node ordering and selects the first feasible unvisited node.

\paragraph{Local search and restarts.}
Each trial starts from a valid directed tour and constructs outgoing and incoming candidate views from the same set of scored edges. The local search activates tour nodes as anchors and first explores direction-preserving 3-opt, followed by sequential odd-depth searches that extend promising alternating add--delete chains. Because directionality obstructs even-depth sequential closes, the solver handles non-sequential 4-opt improvements in a separate stage. After an accepted move is applied, the affected nodes are reactivated until no move family can improve the current tour. The solver then starts the next trial from a perturbed tour and retains the best solution found within the prescribed \(\mathrm{MAX\_TRIALS}\) budget.

\paragraph{Direction-preserving 3-opt.}
For an anchor edge \((t_1,t_2)\) with \(t_2=\operatorname{SUC}(t_1)\), we select
\[
t_4\in\mathcal{C}^{+}_{k}(t_1),
\]
which adds the candidate edge \((t_1,t_4)\), and set \(t_3=\operatorname{PRED}(t_4)\), thereby removing the tour edge \((t_3,t_4)\). We then select
\[
t_6\in\mathcal{C}^{+}_{k}(t_3),
\]
which adds the candidate edge \((t_3,t_6)\), and set \(t_5=\operatorname{PRED}(t_6)\), thereby removing \((t_5,t_6)\). The three removed edges \((t_1,t_2)\), \((t_3,t_4)\), and \((t_5,t_6)\) are replaced by \((t_1,t_4)\), \((t_3,t_6)\), and \((t_5,t_2)\), which is the unique reconnection that preserves the forward orientation of all retained segments.

\paragraph{Odd-depth sequential search.}
If direction-preserving 3-opt does not yield an improvement, we retain the initial anchor edge \((t_1,t_2)\) and continue with an LKH-style sequential search. The search alternates between adding a candidate edge and removing the tour edge incident to the newly reached endpoint. At depth \(r\) of a headward extension, \(t_{2r}\) denotes the current open head. We select
\[
t_{2r+1}\in\mathcal{C}^{-}_{k}(t_{2r}),
\]
add the incoming candidate edge \((t_{2r+1},t_{2r})\), define \(t_{2r+2}=\operatorname{SUC}(t_{2r+1})\), and remove the tour edge \((t_{2r+1},t_{2r+2})\). The newly exposed node \(t_{2r+2}\) becomes the next open head. In the mirrored tailward extension, \(t_{2r-1}\) is the current open tail. We select
\[
t_{2r+2}\in\mathcal{C}^{+}_{k}(t_{2r-1}),
\]
add the outgoing candidate edge \((t_{2r-1},t_{2r+2})\), define \(t_{2r+1}=\operatorname{PRED}(t_{2r+2})\), and remove the tour edge \((t_{2r+1},t_{2r+2})\). The node \(t_{2r+1}\) then becomes the next open tail. Thus, every branched candidate corresponds directly to an inserted edge scored in its true direction, whereas the associated removed edge is determined uniquely by the current tour rather than selected independently. As established in Proposition~\ref{prop:even-depth-sequential} (Appendix~\ref{appendix:directed-kopt-parity}), the corresponding even-depth sequential closes cannot produce a single directed cycle. We therefore retain only depth-three and depth-five closes. Growing the chain from both endpoint views covers complementary directed neighborhoods. The direction-preserving 3-opt and odd-depth sequential searches are repeated for successive eligible anchor edges \((t_1,t_2)\) until the current tour sweep is complete.

\paragraph{Non-sequential 4-opt.}
Non-sequential 4-opt is a subsequent improvement stage rather than a continuation of the sequential search. It starts from a fresh enumeration of anchor nodes over the current tour, so the symbols \(t_1,\dots,t_8\) below denote a new selection rather than the nodes used in the preceding sequential moves. For each anchor node \(t_1\), we set \(t_2=\operatorname{SUC}(t_1)\), making \((t_1,t_2)\) the outgoing tour edge selected as the initial cut. We then select
\[
t_4\in\mathcal{C}^{+}_{k}(t_1)
\]
and define \(t_3=\operatorname{PRED}(t_4)\). After removing the tour edges \((t_1,t_2)\) and \((t_3,t_4)\), we insert \((t_1,t_4)\) and \((t_3,t_2)\). This operation splits the tour into two directed cycles, denoted by
\[
\Gamma_1=t_2\leadsto t_3
\qquad\text{and}\qquad
\Gamma_2=t_4\leadsto t_1.
\]
The partial gain of the split is
\[
G_{\mathrm{split}}
=
C(t_1,t_2)+C(t_3,t_4)
-C(t_1,t_4)-C(t_3,t_2).
\]
To merge \(\Gamma_1\) and \(\Gamma_2\), we remove one tour edge \((t_5,t_6)\) from \(\Gamma_1\) and another tour edge \((t_7,t_8)\) from \(\Gamma_2\), and replace them with the cross-cycle edges \((t_5,t_8)\) and \((t_7,t_6)\). Regardless of the sign of \(G_{\mathrm{split}}\), we consider up to four reconnections by pairing two predefined cut positions on each cycle near the split points. For ATSP, ACVRP, and ACVRPTW, we also search for reconnections in two candidate-guided passes only when \(G_{\mathrm{split}}>0\). In the first pass, we scan the tour edges \((t_5,t_6)\) of \(\Gamma_1\) and select
\[
t_8\in\mathcal{C}^{+}_{k}(t_5)\cap V(\Gamma_2),
\]
which adds \((t_5,t_8)\); the corresponding removed edge is then fixed by \(t_7=\operatorname{PRED}(t_8)\). In the second pass, we symmetrically scan the tour edges \((t_7,t_8)\) of \(\Gamma_2\) and select
\[
t_6\in\mathcal{C}^{+}_{k}(t_7)\cap V(\Gamma_1),
\]
which adds \((t_7,t_6)\); the corresponding removed edge is fixed by \(t_5=\operatorname{PRED}(t_6)\). In our implementation, each cycle scan is restricted to the first \(b=8\) admissible cut positions.

\section{Graph Convolutional Network (GCN)}
\label{appendix: GCN}
We adapt the residual gated GCN of \citet{joshi2019efficient} to score each ordered pair of nodes. Let \(N\) denote the number of nodes after any depot cloning (Appendix~\ref{appendix:giant-tour}). For a single vehicle, \(N=n\). Appendix~\ref{appendix:training-setting} gives the layer dimensions and training configuration.

\paragraph{Input layer.}
Let \(a_i\in\mathbb{R}^{s}\) contain the node attributes listed in Appendix~\ref{appendix:constrained-problems}. At each forward pass, we concatenate \(d-s\) independent standard normal draws with \(a_i\) to obtain \(x_i\in\mathbb{R}^{d}\). For ATSP, \(s=0\). The first channel of \(z_{ij}\in\mathbb{R}^{c}\) is the directed cost divided by the largest cost in the instance. PDTSP adds a second channel that identifies paired nodes and their order. We compute the initial embeddings as follows.
\begin{equation}
x_i^{0} = A_1 x_i,
\qquad
e_{ij}^{0} = A_3\,\mathrm{ReLU}\!\left(A_2 z_{ij} + b_2\right) + b_3,
\end{equation}
where \(A_1\in\mathbb{R}^{h\times d}\), \(A_2\in\mathbb{R}^{h\times c}\), \(A_3\in\mathbb{R}^{h\times h}\), and \(b_2,b_3\in\mathbb{R}^{h}\). Distinct costs in the two directions allow \(e_{ij}^{0}\) and \(e_{ji}^{0}\) to differ.

\paragraph{Graph convolution.}
For each layer \(\ell=0,\ldots,L-1\), let \(f_r^\ell(u)=W_r^\ell u+b_r^\ell\), \(r=1,\ldots,4\), be learned affine maps from \(\mathbb{R}^h\) to \(\mathbb{R}^h\). The edge update first computes
\begin{equation}
\hat e_{ij}^{\,\ell}
= \mathrm{BN}_{e}\!\left(f_1^\ell(e_{ij}^\ell)+f_2^\ell(x_i^\ell)+f_2^\ell(x_j^\ell)\right).
\label{eq:edge_preact}
\end{equation}
The element-wise sigmoid \(\eta_{ij}^{\ell}=\sigma(\hat e_{ij}^{\,\ell})\) gates the message from node \(j\) to node \(i\). The residual updates are
\begin{align}
x_i^{\ell+1}
&=x_i^\ell+\mathrm{ReLU}\!\left(\mathrm{BN}_{x}\!\left(
f_3^\ell(x_i^\ell)+\sum_{j=1}^{N}\eta_{ij}^{\ell}\odot f_4^\ell(x_j^\ell)
\right)\right),\label{eq:node_update}\\
e_{ij}^{\ell+1}
&=e_{ij}^\ell+\mathrm{ReLU}\!\left(\hat e_{ij}^{\,\ell}\right).
\label{eq:edge_update}
\end{align}
Here \(\odot\) denotes element-wise multiplication. Equation~\eqref{eq:node_update} includes \(j=i\). During both training and inference, \(\mathrm{BN}_x\) computes per-channel statistics over all nodes in the current batch, and \(\mathrm{BN}_e\) does so over all ordered pairs in that batch.

\paragraph{Output layer.}
A shared multilayer perceptron maps each final edge embedding to a scalar score,
\begin{equation}
H_{ij}=\mathrm{MLP}(e_{ij}^{L}).
\end{equation}
During training, we mask the diagonal of \(H\) before the row and column normalizations in Equation~\eqref{eq:row-column-probabilities}. The row--column cross-entropy in Equation~\eqref{eq:ranking-loss} supervises the expert successor and predecessor of each node. At inference, we select the top \(k\) off-diagonal entries of each row and column to form the outgoing and incoming candidate lists, respectively.

\newpage
\section{Parity Obstruction for Directed Sequential \(k\)-Opt}
\label{appendix:directed-kopt-parity}

\noindent\emph{Proof of Proposition~\ref{prop:even-depth-sequential}.}
At depth \(d\), the sequential move deletes \(d\) distinct tour edges
\[
e_i=(t_i,h_i),
\qquad i\in\{1,\ldots,d\},
\]
where \(t_i\) and \(h_i\) are, respectively, the tail and head of \(e_i\), so the
edge is directed \(t_i\rightarrow h_i\). Index the deleted edges according to
their order in the sequential exchange chain. With this indexing, the
sequential reconnection adds
\[
t_i\rightarrow h_{i+1},
\qquad i=1,\ldots,d-1,
\]
and closes the chain with
\[
t_d\rightarrow h_1.
\]

Deleting \(e_i=t_i\rightarrow h_i\) leaves \(t_i\) without an outgoing tour
edge and \(h_i\) without an incoming tour edge. After all \(d\) deletions, the
remaining edges of the original tour form \(d\) disjoint forward-oriented
segments. These segments contain all tour vertices, and each begins at a cut
head and ends at a cut tail. We describe their reconnection using two cyclic
orders: the order of the deleted edges along the original tour and the order
imposed by the newly added edges.

\paragraph{Original-tour order.}
Starting from a cut head \(h_i\), follow the original tour forward through
edges that have not been deleted. This traversal ends at the tail of the next
deleted edge encountered along the original tour. If that tail is \(t_j\),
define
\[
\rho(i)=j.
\]
The retained segment beginning at \(h_i\) is therefore
\[
h_i\leadsto t_{\rho(i)}.
\]

To characterize \(\rho\), list the deleted edges in their cyclic order along
the original tour as
\[
e_{q_1},e_{q_2},\ldots,e_{q_d}.
\]
The indices \(q_1,\ldots,q_d\) form a permutation of \(1,\ldots,d\), because
every deleted edge occurs exactly once along the Hamiltonian cycle. Following
the original tour forward from \(h_{q_r}\) reaches the tail \(t_{q_{r+1}}\) of
the next deleted edge. Hence,
\[
\rho(q_r)=q_{r+1},
\qquad r=1,\ldots,d-1,
\]
and, after the last deleted edge,
\[
\rho(q_d)=q_1.
\]
Consequently,
\[
\rho=(q_1\ q_2\ \cdots\ q_d).
\]
Repeatedly applying \(\rho\) visits all \(d\) indices before returning to the
starting index, so \(\rho\) is a \(d\)-cycle.

\paragraph{Sequential-reconnection order.}
Define \(\lambda(i)\) as the index of the cut head connected to \(t_i\) by its
newly added edge. The sequential reconnection gives
\[
\lambda(i)=
\begin{cases}
i+1, & i=1,\ldots,d-1,\\
1, & i=d.
\end{cases}
\]
Thus, the new edge leaving \(t_i\) is
\[
t_i\rightarrow h_{\lambda(i)}.
\]
The action of \(\lambda\) is
\[
1\mapsto2,\quad
2\mapsto3,\quad
\ldots,\quad
d-1\mapsto d,\quad
d\mapsto1.
\]
Therefore,
\[
\lambda=(1\ 2\ \cdots\ d),
\]
which is also a \(d\)-cycle.

\paragraph{Permutation representation of the reconnection.}
The set of all permutations of \(\{1,\ldots,d\}\) is the symmetric group
\(S_d\). Since \(\rho\) and \(\lambda\) are permutations of these \(d\)
indices,
\[
\rho,\lambda\in S_d.
\]

Starting at \(h_i\), following its retained forward segment reaches
\(t_{\rho(i)}\). The new edge leaving this tail then enters
\(h_{\lambda(\rho(i))}\):
\[
h_i
\leadsto
t_{\rho(i)}
\longrightarrow
h_{\lambda(\rho(i))}.
\]
After contracting each retained segment into a single object, let \(\pi(i)\) be the
index of the segment visited immediately after the segment beginning at
\(h_i\). The traversal above gives
\[
\pi(i)=\lambda(\rho(i)),
\qquad\text{and hence}\qquad
\pi=\lambda\circ\rho.
\]
The composition is read from right to left: \(\rho\) first follows a retained
segment from a cut head to a cut tail, and \(\lambda\) then follows the newly
added edge from that tail to the next cut head. Since \(S_d\) is closed under
composition,
\[
\pi\in S_d.
\]

Every permutation decomposes into one or more disjoint permutation cycles.
Here, each cycle of \(\pi\) corresponds to one directed cycle formed by the
reconnected segments. The reconnection therefore forms one directed
Hamiltonian cycle if and only if \(\pi\) consists of one cycle containing all
\(d\) segment indices---that is, if and only if \(\pi\) is a \(d\)-cycle.

\paragraph{Parity obstruction.}
The sign of a permutation records its parity: it is \(+1\) for an even
permutation and \(-1\) for an odd permutation. A cycle containing \(d\)
elements can be decomposed into \(d-1\) pairwise swaps, or transpositions, and
therefore has sign \((-1)^{d-1}\). Since both \(\rho\) and \(\lambda\) are
\(d\)-cycles,
\[
\operatorname{sgn}(\rho)
=\operatorname{sgn}(\lambda)
=(-1)^{d-1}.
\]
The sign of a composition is the product of the individual signs, so
\[
\begin{aligned}
\operatorname{sgn}(\pi)
&=\operatorname{sgn}(\lambda\circ\rho)\\
&=\operatorname{sgn}(\lambda)\operatorname{sgn}(\rho)\\
&=(-1)^{d-1}(-1)^{d-1}\\
&=+1.
\end{aligned}
\]
Thus, \(\pi\) is always an even permutation.

Now suppose, for contradiction, that \(d\) is even and that the reconnection
forms one directed Hamiltonian cycle. Then \(\pi\) must be a \(d\)-cycle.
However, because \(d-1\) is odd, every \(d\)-cycle has sign
\[
(-1)^{d-1}=-1,
\]
contradicting \(\operatorname{sgn}(\pi)=+1\). Hence, when \(d\) is even,
\(\pi\) cannot be a \(d\)-cycle. Because \(\pi\) is a permutation of all
\(d\) segment indices, it must instead decompose into at least two disjoint
cycles. These permutation cycles correspond to separate directed subtours,
so the sequential reconnection cannot join all \(d\) retained segments into
one directed Hamiltonian cycle.

\paragraph{Correspondence with the JV transformation.}
In the JV representation (Appendix~\ref{appendix:ATSP Transformation}),
contract each fixed pair \(\{v,v+n\}\) to \(v\), retaining the distinction
between its departure endpoint \(v\) and its arrival endpoint \(v+n\).
Each admissible routing edge \(\{u,v+n\}\) then decodes uniquely to
\(u\to v\), and each directed arc lifts uniquely to such an edge.
Since the exchange leaves all pairing edges fixed, this bijection maps
the \(d\) deleted and \(d\) inserted routing edges to \(d\) distinct
deletions and \(d\) distinct insertions, preserving the exchange depth.

To see why the sequential structure is preserved, index the deleted
edges as \(\{t_i,h_i+n\}\). Each exposed departure and each exposed
arrival is incident to exactly one inserted edge. The inserted edges
therefore define a permutation \(\lambda\) by
\[
\{t_i,h_{\lambda(i)}+n\}\quad\longleftrightarrow\quad
t_i\to h_{\lambda(i)}.
\]
Following this inserted edge from \(t_i\) and then the deleted edge at
its arrival endpoint takes us to \(t_{\lambda(i)}\). Thus one alternating
step sends \(i\) to \(\lambda(i)\) in both representations, even when
two deleted arcs share an original vertex. The exchange forms a single
alternating chain upon closure if and only if \(\lambda\) is a \(d\)-cycle.

Contracting the fixed pairs also preserves the order of cuts along the
original tour, so \(\rho\) is unchanged. Both representations therefore
induce the same segment permutation \(\pi=\lambda\circ\rho\) and the same
number of resulting cycles. The parity obstruction proved above applies
to the JV representation at exactly the same depth \(d\).

\paragraph{Scope and implementation check.}
The proposition establishes a necessary obstruction only for the
forward-orientation-preserving, one-chain sequential reconnection defined above.
It does not exclude non-sequential even-order exchanges, such as a
direction-preserving double bridge that deliberately creates and then patches
multiple cycles. Nor does it claim that every odd-depth ordering is feasible;
rather, odd depths are not ruled out by parity. To check the implementation, we
exhaustively enumerate the relative cyclic orders of the cut tails while fixing
one tail as the origin. None of the \((d-1)!\) orderings yields a feasible close
at \(d=2,4,6,8\), whereas feasible orderings exist at \(d=3,5,7\).

\newpage
\section{Jonker–Volgenant Transformation}
\label{appendix:ATSP Transformation}
High-quality local-search solvers commonly handle asymmetry by applying the Jonker--Volgenant (JV) transformation, which converts an asymmetric traveling salesman problem (ATSP) into an equivalent symmetric TSP~\cite{jonker1983transforming}. We summarize the transformation below.

\paragraph{Distance Matrix Transformation.} Let \(\text{ATSP}(D)\) denote an ATSP defined by a distance matrix \(D = (d_{ij})\) over the node set \(N = \{1, 2, \dots, n\}\). In general, \(d_{ij} \ne d_{ji}\) for distinct nodes \(i,j\in N\).

Let the modified matrix \(\bar{D}\) be identical to \(D\) except that
\begin{equation}
\bar{d}_{ii} = -M \quad (\text{for all } i \in N),
\end{equation}
where \(M\) is a very large constant.

Let \(U = (u_{ij})\) be an \(n \times n\) matrix with \(u_{ij} = \infty\) for all \(i, j \in N\). The asymmetric instance \(\text{ATSP}(D)\) is transformed into an equivalent symmetric TSP defined on the distance matrix
\begin{equation}
\hat{D} =
\begin{bmatrix}
U & \bar{D} \\
\bar{D}^\top & U
\end{bmatrix},
\end{equation}
which we denote as \(\text{TSP}(\hat{D})\). The node set of \(\text{TSP}(\hat{D})\) is \(\{1, 2, \dots, n, n+1, \dots, 2n\}\).

For sufficiently large \(M\), every optimal solution of \(\text{TSP}(\hat{D})\) contains exactly \(n\) pairing edges of weight \(-M\). Because \(\hat{D}\) is symmetric, each such cycle can be traversed in either direction. We choose the orientation that traverses each pairing edge from arrival to departure, giving
\[
(i_1+n) \to i_1 \to (i_2+n) \to i_2 \to \cdots \to (i_n+n) \to i_n \to (i_1+n),
\]
where \(i_k \in N\) for \(k = 1, 2, \dots, n\).

Up to the two traversal orientations of the symmetric cycle, these tours are in one-to-one correspondence with solutions of the original \(\text{ATSP}(D)\). The ATSP tour is recovered by removing all nodes with indices greater than \(n\) and adding \(nM\) to the transformed tour cost to offset the \(n\) pairing edges of weight \(-M\).

Note that every finite entry of \(\hat{D}\) joins a departure node to an arrival node: the \(-M\) entries form the pairing edges \(\{i, i{+}n\}\), and every other finite edge \(\{i, j{+}n\}\) encodes the directed edge \(i \rightarrow j\).

\begin{figure}[!htbp]
    \centering
    \includegraphics[width=0.68\linewidth]{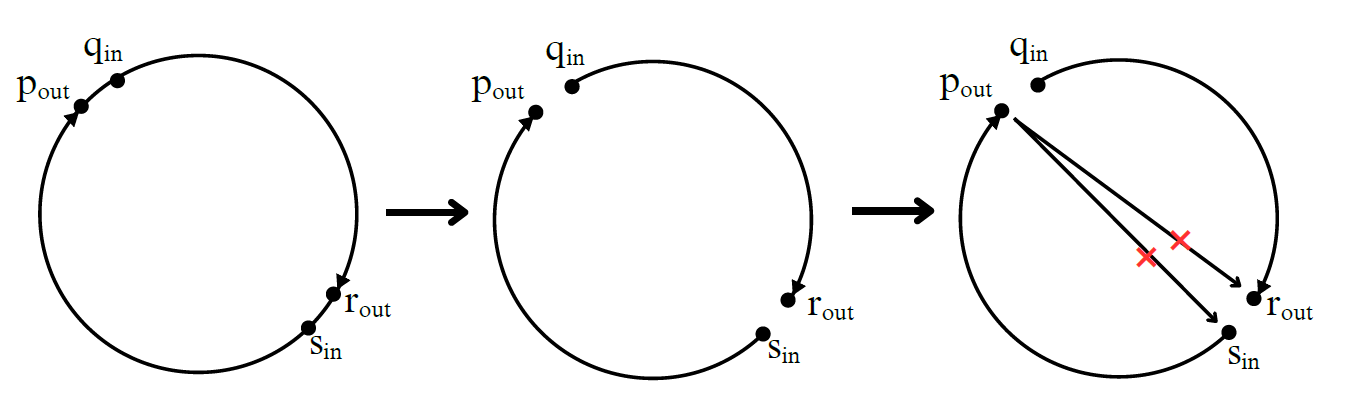}
    \caption{Why ordinary 2-opt fails after JV expansion. Deleting the
    routing edges \(\{p_{\mathrm{out}},q_{\mathrm{in}}\}\) and
    \(\{r_{\mathrm{out}},s_{\mathrm{in}}\}\) leaves two path segments.
    The single-tour 2-opt reconnection adds the departure--departure edge
    \(\{p_{\mathrm{out}},r_{\mathrm{out}}\}\) and the arrival--arrival
    edge \(\{q_{\mathrm{in}},s_{\mathrm{in}}\}\), both of which lie in
    the forbidden diagonal blocks of the transformed matrix.}
    \label{fig:jv-2opt-failure}
\end{figure}

\paragraph{Why the JV expansion does not restore segment reversal.}
Although \(\hat{D}\) is symmetric, its admissible edge structure remains
bipartite: every routing edge connects a departure node to an arrival
node, while departure--departure and arrival--arrival edges lie in the
forbidden diagonal blocks \(U\). Figure~\ref{fig:jv-2opt-failure}
illustrates the consequence for the ordinary symmetric 2-opt move.
Consider deleting the routing edges
\(\{p_{\mathrm{out}},q_{\mathrm{in}}\}\) and
\(\{r_{\mathrm{out}},s_{\mathrm{in}}\}\), which encode the directed edges
\(p\rightarrow q\) and \(r\rightarrow s\), respectively. Forming a
single tour through the usual 2-opt reconnection requires reversing one
of the two retained segments and adding
\(\{p_{\mathrm{out}},r_{\mathrm{out}}\}\) and
\(\{q_{\mathrm{in}},s_{\mathrm{in}}\}\). These are a
departure--departure edge and an arrival--arrival edge, respectively,
and are therefore forbidden. The alternative cross-role reconnection,
using \(\{p_{\mathrm{out}},s_{\mathrm{in}}\}\) and
\(\{r_{\mathrm{out}},q_{\mathrm{in}}\}\), contains only admissible edge
types but closes the two retained paths separately, producing two
subtours. Hence, no non-trivial 2-opt move exists within the valid JV
tour space.

More generally, deleting routing edges from a valid JV tour produces
segments with one arrival endpoint and one departure endpoint. Reversing
a proper subset of these segments creates boundaries at which two
arrival endpoints or two departure endpoints must be joined. Because
such edges are forbidden, every segment in a feasible reconnection must
retain its original direction unless the entire symmetric tour is
traversed in reverse; this global reversal changes only the traversal
convention, not the direction of any proper subset of ATSP segments.
LKH-3 can therefore apply its symmetric sequential-exchange machinery
after JV expansion, but only branches that preserve the direction of
every retained ATSP segment can close into a valid transformed tour. The transformation symmetrizes the
representation without recovering the segment-reversal freedom of a
genuinely symmetric TSP, yielding the direction-preservation premise
used in Proposition~\ref{prop:even-depth-sequential}. Table~\ref{tab:jv-native-analysis}
summarizes the accompanying representational overhead.

\begin{table}[!htbp]
\centering
\small
\begin{tabular}{@{}lll@{}}
\toprule
Representation & LKH-3/JV & Native \\
\midrule
Search vertices & \(2n\) & \(n\) \\
Fixed pairing edges & \(n\) & \(0\) \\
Tour decisions & \(n\) & \(n\) \\
Dense guide entries & \(4n^{2}\) & \(n^{2}\) \\
Edge \(i\!\rightarrow\!j\) & \(\{i,\,j{+}n\}\) & \((i,j)\) \\
\bottomrule
\end{tabular}
\caption{Representational cost of exposing an \(n\)-node ATSP to a symmetric LKH engine. The \(4n^{2}\) guidance count refers to the dense heatmap interface; most entries encode transformation structure rather than learned routing information.}
\label{tab:jv-native-analysis}
\end{table}
\paragraph{Tour Conversion.} Traverse the symmetric tour so that each arrival node \(i+n\) immediately precedes its paired departure node \(i\). The sequence \((i+n)\to i\to(j+n)\to j\) then decodes to \(i\to j\). Removing the arrival nodes in this orientation yields the ATSP tour.

\section{Training Details}
\label{appendix:Training Details}
\subsection{Training Setting}
\label{appendix:training-setting}
\paragraph{Hardware.}
We train the learned-guidance GCN on a single NVIDIA A100-SXM4 GPU with 40\,GB of memory. All solver evaluations are conducted on a machine equipped with a 13th Gen Intel Core i9-13900H CPU and an NVIDIA RTX 4060 GPU with 8\,GB of memory.

\subsubsection{Neural Network Architecture}
Each model uses \(d=32\) input features per node, \(L=10\) residual gated GCN layers of width \(h=128\), and a three-layer MLP head (Appendix~\ref{appendix: GCN}). The count of 719{,}745 trainable parameters in Section~4.1 applies to PDTSP. Its second edge channel adds 128 weights to \(A_2\). The four single-channel models each have 719{,}617 parameters.

\subsubsection{Expert Labels}
For ATSP, we solve the JV-transformed instance with Concorde and decode the resulting tour as described in Appendix~\ref{appendix:ATSP Transformation}. For the four constrained families, we use LKH-3. Each directed arc \(i\to j\) in the expert tour supplies two targets. Column \(j\) is the target in row \(i\), and row \(i\) is the target in column \(j\). For multi-vehicle instances, these targets use the depot copies defined in Appendix~\ref{appendix:giant-tour}.

\subsubsection{Training Configuration}
For each family, we reserve 10\% of the 50{,}000 labeled instances for validation and train for 200 epochs on the remainder. We minimize the row--column cross-entropy in Equation~\eqref{eq:ranking-loss} with AdamW, using a cosine schedule from \(3\times10^{-4}\) to \(1.5\times10^{-5}\). We apply weight decay of \(10^{-4}\) to weight matrices and exclude biases and normalization parameters. We retain the checkpoint with the lowest validation loss. The weighted binary cross-entropy baseline uses the same architecture, data, and training budget.

\subsection{Training Curves}
\begin{figure}[!htbp]
    \centering
    \includegraphics[width=0.32\linewidth]{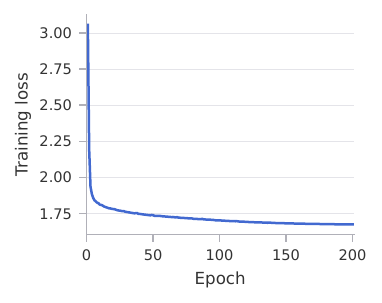}
    \hfill
    \includegraphics[width=0.32\linewidth]{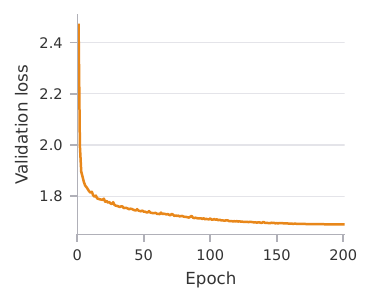}
    \hfill
    \includegraphics[width=0.32\linewidth]{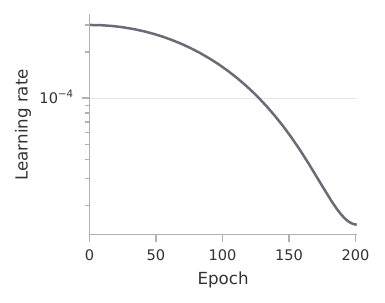}
    \caption{ATSPTW training loss (left), validation loss (middle), and cosine learning-rate schedule (right).}
    \label{fig:training-curves}
\end{figure}

Figure~\ref{fig:training-curves} shows a representative ATSPTW run. Training and validation losses drop sharply in the first few epochs and then decline more gradually. Validation loss reaches its minimum of 1.690 at epoch 197.

\newpage
\section{Constrained Problem Definitions and Penalties}
\label{appendix:constrained-problems}

An ATSP instance consists of a node set \(V\) with a designated depot and directed costs \(c_{ij}\) for \(i\ne j\). A tour \(T\) starts at the depot, visits each customer exactly once, and returns to the depot. The objective is to minimize \(c(T)=\sum_{(i,j)\in T}c_{ij}\). For a set of routes, the objective sums their costs, and each customer must appear on exactly one route.

Each constrained family adds a nonnegative penalty \(P_{\mathcal C}(T)\) that vanishes exactly when the tour or route set is feasible. A move improves the solution if it reduces the penalty or, at equal penalty, reduces the cost. The following sections specify the penalties and the problem attributes supplied to the GCN. Appendix~\ref{appendix: Instances Generation} describes how we generate instances.

\subsection{Giant-Tour Representation of Multi-Vehicle Families}
\label{appendix:giant-tour}
Depot cloning reduces each multi-vehicle family to the single-cycle representation searched by the solver. For an instance with \(n\) nodes and a fleet of \(m\) vehicles, the depot is replicated into \(m\) copies, yielding \(N=n+m-1\) search nodes. Every copy inherits the depot's rows and columns of \(c\) and its constraint attributes, and travel between depot copies has zero cost. A directed Hamiltonian cycle over these \(N\) nodes decodes into at most \(m\) routes. Specifically, each maximal depot-free segment between consecutive depot copies represents one vehicle's round trip from the depot. Adjacent depot copies encode an unused vehicle, so a feasible solution may use fewer than \(m\) routes. All penalties below are evaluated on this decoded route set. Only the size of the directed candidate interface changes: the model produces a guidance matrix \(H\in\mathbb{R}^{N\times N}\) for the clone-expanded instance, and its rows and columns define the outgoing and incoming candidate lists exactly as in the unconstrained case. The single-vehicle families, ATSPTW and PDTSP, retain the original \(n\)-node representation.

\subsection{Capacitated Routing (ACVRP)}
\paragraph{Definition and penalty.}
Each customer \(i\) carries a demand \(q_i>0\), and \(m\) vehicles of capacity \(Q\) operate from the depot. A solution is feasible when every customer is visited exactly once by one vehicle and every route load respects the capacity. The penalty is the total overload,
\[
P_{\mathrm{cap}}(T)=\sum_{r\in T}\max\Bigl(0,\;\sum_{i\in r} q_i - Q\Bigr),
\]
summed over the routes \(r\) of \(T\).

\paragraph{Model features.}
The node features are \([\,\mathbf{1}_{\mathrm{depot}},\; q_i/Q\,]\), with every depot copy inheriting the original depot's features. As in ATSP, the edge feature is the normalized distance.

\subsection{Time Windows (ATSPTW)}
\paragraph{Definition and penalty.}
Each node \(i\) carries a window \([e_i,l_i]\), with service times folded into the travel costs. The vehicle leaves the depot at the opening of the depot window \([0,h]\), and arrival times follow the forward walk
\[
a_{\sigma(i)}=\max(a_i,e_i)+c_{i,\sigma(i)},
\]
so arriving early incurs waiting but no cost. The penalty is the total lateness,
\[
P_{\mathrm{tw}}(T)=\sum_{i}\max\bigl(0,\;a_i-l_i\bigr),
\]
where the sum runs over every visit \emph{including the final return to the depot}, whose own deadline \(h\) applies. A tour is feasible when every deadline, including the return, is met; early arrivals never violate feasibility.

\paragraph{Model features.}
The node features are \([\,\mathbf{1}_{\mathrm{depot}},\; e_i/h,\; l_i/h\,]\). Their last two entries determine the normalized window width \((l_i-e_i)/h\). The edge feature is the normalized distance.

\subsection{Pickup and Delivery (PDTSP)}
\paragraph{Definition and penalty.}
A single vehicle departs from the depot; \(K\) disjoint pickup--delivery pairs \((p_j,d_j)\) are planted over the customers, and each pickup must precede its delivery. Writing \(\pi_T(v)\) for the position of node \(v\) in the visiting order of \(T\) starting from the depot, the penalty counts the violated pairs,
\[
P_{\mathrm{pd}}(T)=\sum_{j=1}^{K}\mathbf{1}\bigl[\pi_T(d_j)<\pi_T(p_j)\bigr].
\]
Precedence is always satisfiable (any topological order of the pairs is feasible), so infeasibility can arise only from the search, not from the instance.

\paragraph{Model features.}
The node features are \([\,\mathbf{1}_{\mathrm{depot}},\;\mathbf{1}_{\mathrm{pickup}},\;\mathbf{1}_{\mathrm{delivery}}\,]\). Because these node flags do not identify which pickup is paired with which delivery, pair identity is encoded in a second \emph{edge} channel alongside the normalized distance. This channel is \(+1\) on \(p_j\rightarrow d_j\), \(-1\) on \(d_j\rightarrow p_j\), and \(0\) elsewhere.

\subsection{Composed Families (ACVRPTW)}
\paragraph{Definition and penalty.}
Capacity and time windows compose on the clone representation of Appendix~\ref{appendix:giant-tour}. The time-window walk is evaluated \emph{per route}: the clock resets at every depot copy, each route departs at the opening of the depot window, and each route's return is checked against the depot deadline. The penalties are additive,
\[
P_{\mathcal C}(T)=P_{\mathrm{cap}}(T)+P_{\mathrm{tw}}(T),
\]
and the penalty-first acceptance rule operates on this combined scalar.

\paragraph{Model features.}
On the clone-expanded instance, the node features are \([\,\mathbf{1}_{\mathrm{depot}},\; q_i/Q,\; e_i/h,\; l_i/h\,]\), with every depot copy inheriting the original depot's features. The edge feature is the normalized distance.

\section{Instance Generation}
\label{appendix: Instances Generation}
\subsection{ATSP Instances}
We generate training ATSP instances from a simple, generic random distribution using the following procedure.

\begin{enumerate}
    \item \textbf{Sampling coordinates.}
    Sample each node coordinate $\mathbf{x}_i$ independently and uniformly from the unit square; that is, $x_{i1}, x_{i2} \sim U(0,1)$. The Euclidean distance between nodes $i$ and $j$ is
    \begin{equation}
    \overline{d}_{ij} = \lVert \mathbf{x}_i - \mathbf{x}_j \rVert_2.
    \end{equation}

\item \textbf{Constructing the relative distance matrix.}
We define a relative distance matrix \(\tilde{\Gamma} \in \mathbb{R}^{n \times n}\) and set the final distance matrix to \(\Gamma_{ij} = \tilde{\Gamma}_{ij} \cdot \overline{d}_{ij}\). Although \(\tilde{\Gamma}\) is generally asymmetric, we first construct a symmetric base and then inject controlled asymmetry. This design captures the intuition that \(\Gamma_{ij}\) and \(\Gamma_{ji}\) remain highly correlated even when they are unequal. We construct the two components separately.

\begin{enumerate}
    \item[(a)] \textit{Symmetric component.}
    Generate a symmetric matrix \(\tilde{\Gamma}^{\text{sym}}\) as:
    \begin{equation}
    \tilde{\Gamma}^{\text{sym}} = \exp\left\{ Y \right\}, \quad \text{where} \quad Y = \frac{1}{\sqrt{2}} \left( \tilde{Y} + \tilde{Y}^\top \right),
    \end{equation}
    with element-wise exponentiation: \((\tilde{\Gamma}^{\text{sym}})_{ij} = \exp(Y_{ij})\).
    For \(i\ne j\), the two terms are independent, so scaling by \(1/\sqrt{2}\) preserves the variance of each off-diagonal entry.
    \begin{equation}
    \operatorname{Var}\left( \frac{1}{\sqrt{2}} (\tilde{Y}_{ij} + \tilde{Y}_{ji}) \right) = (\bar{s}^{\text{sym}})^2.
    \end{equation}
    Here, \(\tilde{Y}_{ij} \sim \mathcal{N}(0, (\bar{s}^{\text{sym}})^2)\) i.i.d., so \(Y_{ij}\) is Gaussian and \((\tilde{\Gamma}^{\text{sym}})_{ij} = \exp(Y_{ij})\) follows a log-normal distribution. This design induces symmetry in log-space:
    \begin{equation}
    \mathbb{P}\left[\frac{1}{r} < (\tilde{\Gamma}^{\text{sym}})_{ij} < \frac{1}{t}\right] = \mathbb{P}\left[t < (\tilde{\Gamma}^{\text{sym}})_{ij} < r\right], \quad \forall r > t > 1.
    \end{equation}
    In our implementation, we use \(\bar{s}^{\text{sym}} = 0.5\).

    \item[(b)] \textit{Anti-symmetric component.}
    To introduce asymmetry, we sample an anti-symmetric matrix:
    \begin{equation}
    \tilde{\Gamma}^{\text{asym}} = \frac{1}{\sqrt{2}} \left( Z - Z^\top \right),
    \end{equation}
    where \(Z_{ij} \sim \mathcal{N}(0, (\bar{s}^{\text{asym}})^2)\) i.i.d., and \(\bar{s}^{\text{asym}} = 0.05\).
\end{enumerate}

\item[] Finally, we combine the two components to form the relative distance matrix:
\begin{equation}
\tilde{\Gamma} = \tilde{\Gamma}^{\text{sym}} \odot \left(1 + \tilde{\Gamma}^{\text{asym}}\right),
\end{equation}
where \(\odot\) denotes element-wise multiplication. The resulting ATSP distance from node \(i\) to node \(j\) is
\begin{equation}
\Gamma_{ij} = \tilde{\Gamma}_{ij} \cdot \overline{d}_{ij}.
\end{equation}

\end{enumerate}

\subsection{Constrained-Family Instances}
All constrained families reuse the ATSP cost distribution above, with each cost matrix obtained from a subset of the sampled nodes. Their generators follow a common design principle: constraints should shape the optimal tour, feasibility should either hold by construction or be screened explicitly, and planted solutions should not leak into the labels. Each generator exposes a small set of tightness controls. The main experiments use settings that pass the pretest. Appendix~\ref{appendix:pretest-sets} also evaluates rejected settings as controls.

\paragraph{ACVRP.}
Demands are generated \emph{partition-first}. Customers are partitioned into planted routes whose sizes are drawn uniformly from \(\{4,\dots,8\}\). Each route receives a target load \(\operatorname{round}(u_j Q)\), where \(u_j\sim U[0.90,0.98]\) and \(Q=100\), and a symmetric Dirichlet draw splits that load into integer demands of at least one. This construction guarantees a feasible full-fleet packing while keeping capacity tight. A subsequent spatial-clustering step assigns the largest demands to 60\% of the customers within geographic clusters whose aggregate loads exceed \(Q\). Consequently, demand cannot be inferred from geometry alone, and feasible solutions require demand-aware detours.

\paragraph{ATSPTW.}
Time windows are drawn uniformly at random over a scheduling horizon scaled by an inexpensive per-instance estimate of tour length. One control determines the horizon slack, and another determines the width of each customer's window. Because the windows do not reference a planted tour, they cannot leak one into the labels. Feasibility is not guaranteed by construction; instead, the pretest's labelability requirement screens infeasible settings. The training family mixes three tightness settings accepted by the pretest.

\paragraph{PDTSP.}
Pickup--delivery pairings are planted using two controls: the paired fraction \(u\) and the partner geometry \(\textit{mode}\in\{\textit{near},\textit{random},\textit{far}\}\). The latter selects partners from nearby, random, or distant customers, and pickup and delivery roles are then assigned at random. The training family mixes the accepted settings \((u,\textit{mode})\in\{(1.0,\textit{near}),\,(0.6,\textit{random}),\,(0.3,\textit{near})\}\).

\paragraph{ACVRPTW.}
A naive composition of the capacity and time-window generators often fails because tight packing makes the capacity-feasible partition nearly unique, whereas windows drawn independently of that partition are unlikely to admit it. We therefore \emph{anchor the windows to a planted schedule}. After scheduling the planted routes once, we position each customer's window to include its planted arrival time. This construction guarantees at least one jointly feasible solution while keeping route membership capacity-dependent and allowing the window width to blur the visiting order. The training family mixes three tightness settings accepted by the pretest.

\subsection{Accepted and Rejected Training Sets for the Pretest Ablation}
\label{appendix:pretest-sets}
We apply the pretest in Equation~\eqref{eq:bindingness-statistics} to a pilot sample from each generator setting. For each constraint channel \(q\), we compare the expert cost after relaxing \(q\) with the original cost. We also solve the instance with permuted attributes and test the resulting tour against the original assignment. The setting passes for \(q\) if the original instances are labelable, the mean relative cost change is below \(-5\%\), and the violation rate exceeds \(95\%\).

For the ablation in Table~\ref{tab:ci-test}, we train separate models on accepted and rejected sets using the same expert, training procedure, and budget within each family. We evaluate both models on the same held-out instances at 1, 10, and 100 trials. The test sets comprise 128 Amazon instances each for ACVRP and ACVRPTW and 49 AFG instances for ATSPTW. We report the number of feasible solutions and compute the mean gap over feasible runs only.

To construct the rejected sets, we relax capacity constraints for ACVRP, time windows for ATSPTW, and both constraints for ACVRPTW. We retain the corresponding input features so that the models still receive the constraint information. We exclude PDTSP from the paired ablation because no setting in our generator grid made the precedence constraints inactive while preserving the pickup--delivery pairings.

\newpage
\section{Amazon 2021 Last-Mile Delivery Dataset}
\label{appendix: Amazon Dataset}
The training split of the 2021 Amazon Last Mile Routing Research Challenge contains 6{,}112 delivery routes from the metropolitan areas of Austin, Boston, Chicago, Los Angeles, and Seattle~\cite{merchan20222021}. Each route records the driver's stop sequence, the stop coordinates, and the estimated travel times between stops.

\begin{figure}[htbp]
    \centering
    \includegraphics[width=0.5\linewidth]{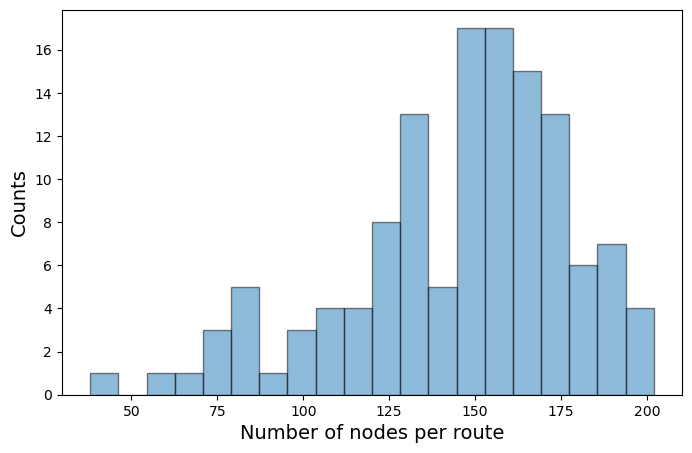}
    \caption{Distribution of the number of stops per route.}
    \label{fig:Amazon_lastmile_data}
\end{figure}

\begin{figure}[htbp]
    \centering
    \includegraphics[width=0.5\linewidth]{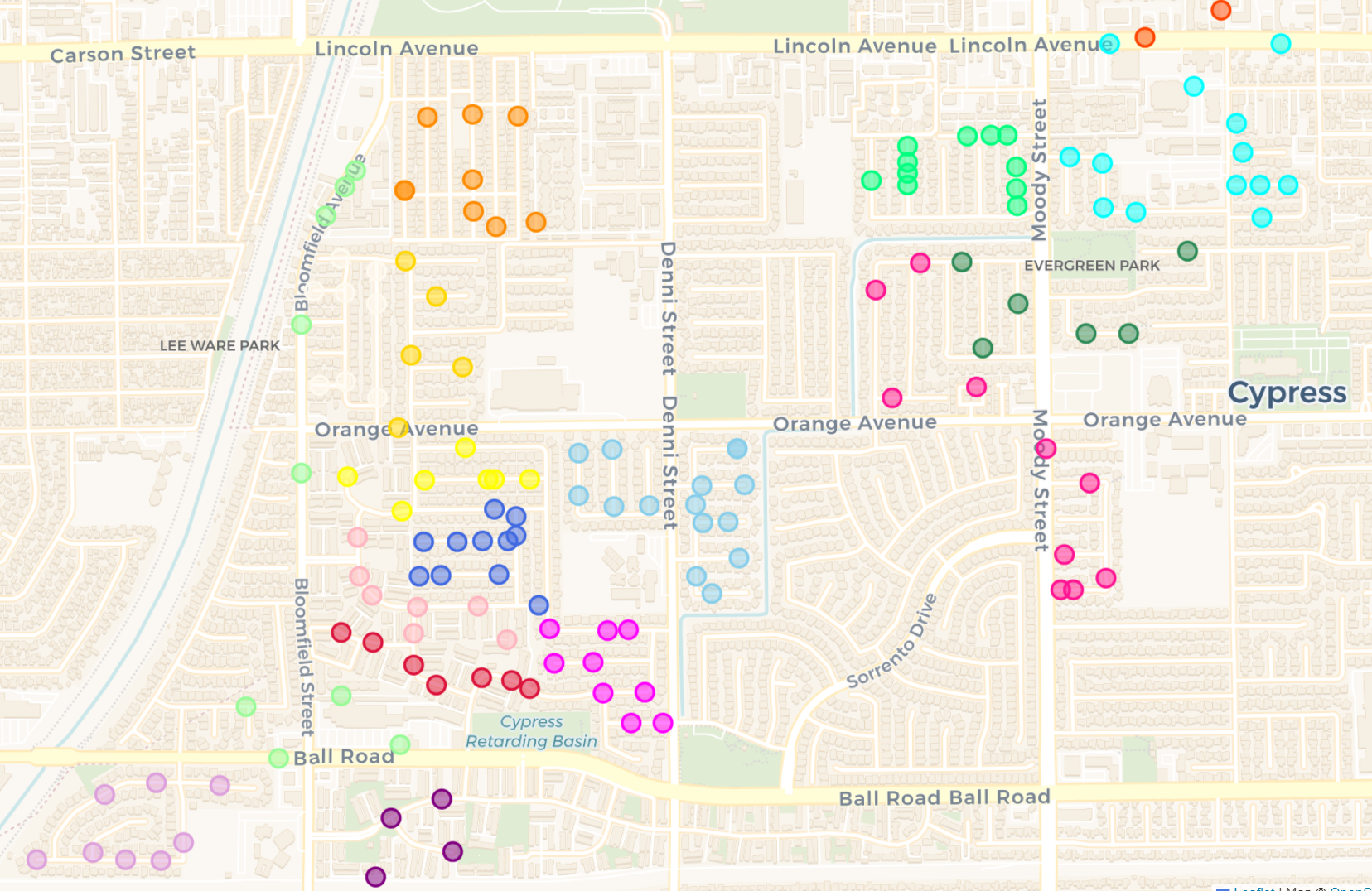}
    \caption{Geographic distribution of stops in one example instance.}
    \label{fig:map_example}
\end{figure}

We randomly select 128 instances from this dataset for evaluation. Figure~\ref{fig:Amazon_lastmile_data} shows the distribution of their numbers of stops. We use the expected travel time between each pair of stops directly as the corresponding entry in the distance matrix. These travel times are asymmetric: traveling from stop \(x\) to stop \(y\) may take a different amount of time than traveling from \(y\) to \(x\), owing to one-way streets, traffic patterns, and related road-network effects. Figure~\ref{fig:map_example} shows the geographic distribution of stops in one example instance.

\begin{figure}[htbp]
    \centering
    \includegraphics[width=0.5\linewidth]{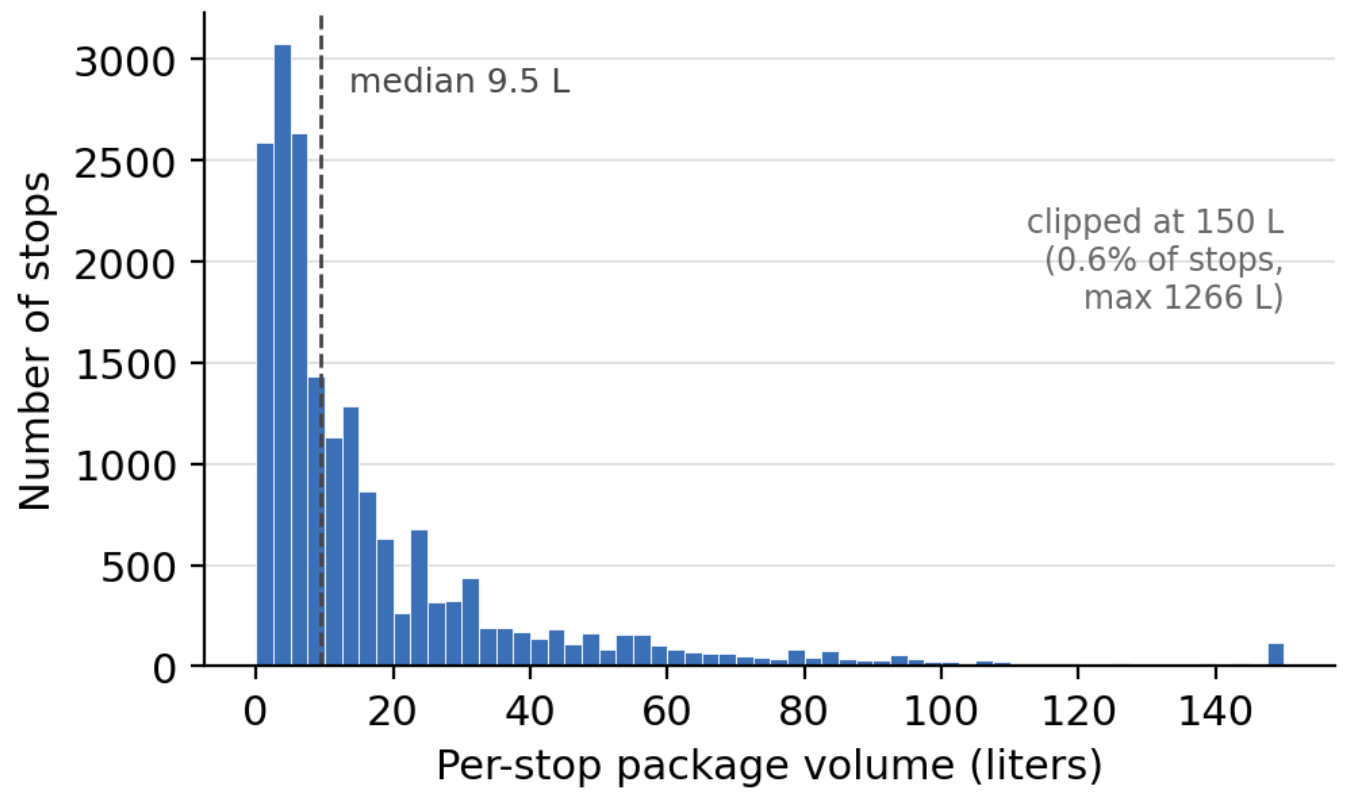}
    \caption{Distribution of per-stop package volume over the 18{,}500 customer stops of the 128 Amazon ACVRP test instances.}
    \label{fig:amazon_demand_dist}
\end{figure}

Beyond travel times, the dataset records the packages delivered at each stop, including their physical dimensions, and the capacity of the van assigned to each route. We use this information to define demands for the Amazon ACVRP instances. Specifically, a stop's demand is the total volume of its packages, computed by summing the rectangular volume (depth $\times$ height $\times$ width) of every package and rounding the result to liters, with a minimum demand of one liter per customer. The depot is the route's actual delivery station and has zero demand, rather than being represented by a geometric proxy. Figure~\ref{fig:amazon_demand_dist} shows the resulting demand distribution across the 18{,}500 customer stops in the 128 Amazon ACVRP test instances. The distribution is strongly right-skewed, with a skewness of 8.8. The median stop receives 9.5 liters of packages, compared with a mean of 18.7 liters; the 95th and 99th percentiles are 69 and 131 liters, respectively, and the largest demand exceeds 1{,}200 liters. The heaviest 10\% of stops account for 45\% of the total delivered volume. This heterogeneity distinguishes real last-mile demand from the uniform or narrowly distributed demands common in synthetic ACVRP benchmarks. It also makes capacity binding on these instances because a small number of bulky stops restricts which customers can share a route.

\begin{figure}[htbp]
    \centering
    \includegraphics[width=0.5\linewidth]{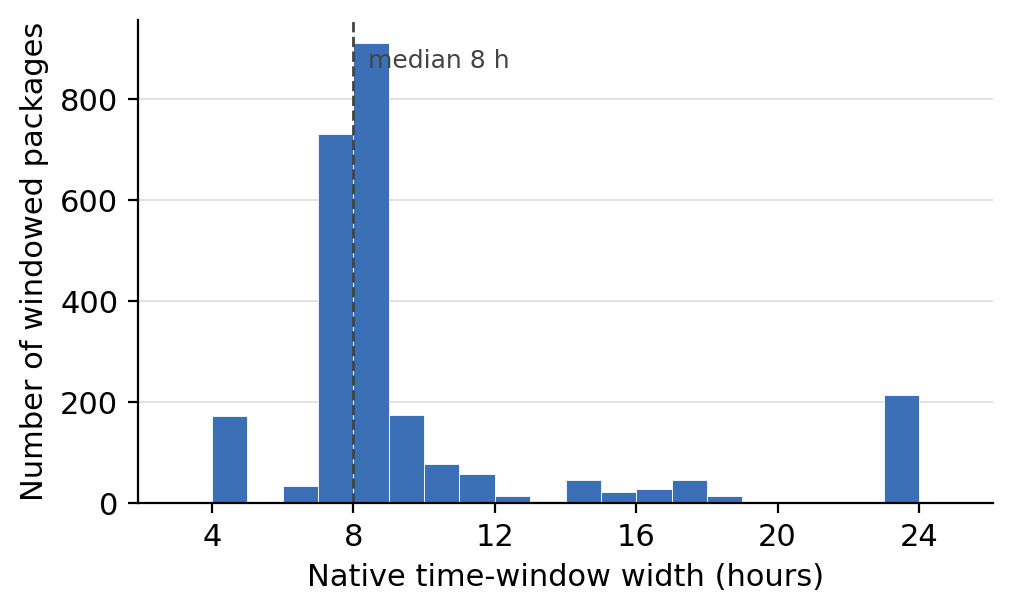}
    \caption{Width distribution of the 2{,}560 native package time windows on the 128 Amazon test instances.}
    \label{fig:amazon_tw_width_dist}
\end{figure}

The dataset also records delivery time windows at the package level, but the native windows in our 128 test instances are sparse and loose. Only 8.3\% of the 30{,}748 packages have a time window, and these packages cover 6.6\% of customer stops. Across instances, the median coverage is 5.5\% of stops, and the maximum is 28\%. Figure~\ref{fig:amazon_tw_width_dist} shows the width distribution of the 2{,}560 native windows. Windows lasting 7--8 hours account for nearly two-thirds of the total, with a secondary concentration near 24 hours that is effectively unconstrained; no window is narrower than 3.5 hours. Moreover, the median deadline occurs 8.4 hours after the route's recorded departure, several times the driving duration of these routes, and 44\% of the windows are already open at departure.

Because the native Amazon time windows are sparse and loose, we construct tighter customer-level time windows for the Amazon ACVRPTW benchmark. For each instance, we first obtain a set of capacity-feasible routes and record the arrival time at each customer. We then assign each customer a time window containing its recorded arrival time. Provided that the reference routes satisfy the depot deadline, this construction guarantees at least one jointly feasible solution. We retain the Amazon-derived travel times, customer demands, and fleet configuration.

\end{document}